\RequirePackage{fix-cm}
\documentclass[11pt]{article}
	
    \makeatletter
    \renewcommand\section{\@startsection {section}{1}{\z@}%
                                       {-3.5ex \@plus -1ex \@minus -.2ex}%
                                       {2.3ex \@plus.2ex}%
                                       {\normalfont\fontfamily{phv}\fontsize{16}{19}\bfseries}}
    \renewcommand\subsection{\@startsection{subsection}{2}{\z@}%
                                         {-3.25ex\@plus -1ex \@minus -.2ex}%
                                         {1.5ex \@plus .2ex}%
                                         {\normalfont\fontfamily{phv}\fontsize{14}{17}\bfseries\itshape}}
    \renewcommand\subsubsection{\@startsection{subsubsection}{3}{\z@}%
                                        {-3.25ex\@plus -1ex \@minus -.2ex}%
                                         {1.5ex \@plus .2ex}%
                                         {\normalfont\normalsize\fontfamily{phv}\fontsize{14}{17}\selectfont\itshape}}
    \makeatother
	
	\usepackage{amsmath}
	\usepackage{graphicx}
	\usepackage{enumerate}
	\usepackage{url} 
    \usepackage{xcolor}
	
\usepackage[letterpaper,margin=1in]{geometry}
\usepackage{setspace}
\usepackage[T1]{fontenc}

\usepackage{amssymb,amsfonts,amsthm,bm,mathtools,booktabs,multirow,placeins,microtype}
\usepackage[american]{babel}
\usepackage{csquotes}
\usepackage[round,authoryear,sort]{natbib}
\makeatletter
\DeclareRobustCommand{\APAand}{\ifNAT@swa\&\else and\fi}
\makeatother
\usepackage[hidelinks]{hyperref}
\usepackage{xr}
\newtheorem{proposition}{Proposition}
\newtheorem{assumption}{Assumption}
\theoremstyle{remark}

\newcommand{\opnorm}[1]{\left\|#1\right\|_2}
\newcommand{\vnorm}[1]{\left\|#1\right\|_2}
\newcommand{\E}{\mathbb E}
\newcommand{\RR}{\mathbb R}

\newcommand{\spacingset}[1]{\renewcommand{\baselinestretch}{#1}\small\normalsize\fontsize{11pt}{13pt}\selectfont
  \setlength{\abovedisplayskip}{7pt plus 2pt minus 2pt}%
  \setlength{\belowdisplayskip}{7pt plus 2pt minus 2pt}%
  \setlength{\abovedisplayshortskip}{0pt plus 2pt}%
  \setlength{\belowdisplayshortskip}{5pt plus 2pt minus 1pt}}

\usepackage{caption}
\DeclareCaptionFont{iisecaption}{\def\baselinestretch{1.5}\fontsize{11pt}{13pt}\selectfont}
\begin{document}
\spacingset{1}
\raggedbottom
\begin{center}

  {\LARGE\bfseries A Conditional Diffusion-based Model with Adaptive
  Transformation Fields for Probabilistic Forecasting\par}

  \vspace{1em}

  {\large
  Jiawei Guo\textsuperscript{1} and Meng Zhao\textsuperscript{1}
  \par}

  \vspace{0.5em}

  {\normalsize
  \textsuperscript{1} Department of Industrial and Systems Engineering,
  Lehigh University, Bethlehem, PA, USA
  \par}

  \vspace{0.3em}

  {\normalsize
  \par}

\end{center}

\medskip
\bigskip
\medskip
\bigskip

\renewcommand{\abstractname}{\fontsize{11pt}{13pt}\selectfont Abstract}
\begin{abstract}
\spacingset{1.5}
Probabilistic forecasting of spatial fields and temporal trajectories requires modeling not only marginal predictive distributions but also the cross-dimensional dependence among outcomes. However, existing forecasting models often provide limited flexibility in combining information across these dimensions, making it difficult to explicitly characterize their interactions. To address this challenge, we propose Adaptive Transformation Fields (ATF), which integrates input-dependent transformations into conditional diffusion models for probabilistic forecasting. ATF supports additive aggregation of individual corrections and their compositional integration through residual transformations, enabling the representation of higher-order interactions. The proposed framework is evaluated through two real-world case studies: weather forecasting on the ERA5 dataset and traffic forecasting on the METR-LA dataset. Benchmark results show that ATF improves marginal and joint probabilistic forecasting scores over conventional diffusion baselines in both applications, highlighting the value of adaptive transformations for structured probabilistic forecasting.
\end{abstract}

\noindent\textit{Keywords:} Probabilistic forecasting; Conditional diffusion models; Adaptive transformation field; Low-rank transformations; Spatiotemporal forecasting.

\spacingset{1.5}

\section{Introduction}
\label{sec:introduction}

Many engineering systems exhibit complex variations across spatial and temporal dimensions. For example, in a weather forecasting system, changes in atmospheric conditions at one location are often associated with evolving patterns across neighboring regions. Similarly, in transportation systems, traffic congestion can propagate through a road network, affecting multiple sensors over time. Although historical observations provide valuable information about these dynamics, the future evolution of such systems remains uncertain. Consequently, probabilistic forecasting must go beyond predicting a single future outcome and characterize multiple plausible scenarios together with their associated uncertainty and dependence structures.

Traditional probabilistic forecasting approaches characterize future uncertainty by learning conditional distributions from historical observations \citep{gneiting2014probabilistic, NEURIPS2018_5cf68969, NEURIPS2019_0b105cf1}. More recently, deep generative models, particularly conditional diffusion models, have provided a flexible mechanism for generating multiple future scenarios. These models progressively transform random noise into plausible future outcomes under the guidance of observed historical information. For example, TimeDiff incorporates short-term temporal patterns into conditional diffusion for time series forecasting \citep{shen2023icml}. In weather forecasting, GenCast generates global probabilistic weather trajectories conditioned on recent atmospheric states \citep{price2025gencast}. Similarly, DiffSTG employs denoising diffusion models to generate probabilistic traffic forecasts while accounting for the connectivity of road networks \citep{wen2023diffstg}. These developments demonstrate the potential of generative models for representing predictive uncertainty in complex engineering systems.

Despite these advances, generating multiple plausible forecasts does not necessarily ensure that the dependencies among outcomes are adequately represented. In particular, accurate marginal predictive distributions at individual locations or sensors do not guarantee a coherent joint predictive distribution across the full spatial or temporal domain \citep{schefzik2013ensemble, moller2013multivariate}. Consider two traffic forecasting models that produce similar predictive distributions at every sensor. Their generated ensembles may nevertheless differ substantially in how traffic speeds vary together across the network. One model may capture the simultaneous development of congestion across neighboring sensors, whereas the other may generate spatially inconsistent traffic patterns. These differences can lead to substantially different assessments of system-level uncertainty and downstream engineering decisions \citep{scheuerer2015variogram}. Therefore, structured probabilistic forecasting requires not only accurate marginal predictions but also an effective representation of the joint dependence structures among future outcomes. A key methodological challenge is how to adaptively combine information across multiple dimensions when generating these structured forecasts. Existing spatiotemporal forecasting models employ various information-mixing mechanisms, including attention-based modeling \citep{liu2024retrieval}, multiscale aggregation \citep{ICLR2024_a7ac8a21}, and graph-based propagation \citep{lin2025temporalquery}. However, explicitly representing and analyzing the interactions among multiple input-dependent transformations remains challenging. The relevance of information from different dimensions can vary with the observed conditions and the evolving representations during the forecasting process. Consequently, fixed aggregation mechanisms may be insufficient to capture these instance-specific interactions. Moreover, when multiple transformations are composed sequentially, their combined effect includes not only individual transformation contributions but also higher-order interaction terms. Conventional additive aggregation retains the individual effects but does not explicitly represent these compositional interactions. 

To address these challenges, we propose the Adaptive Transformation Field (ATF), a framework that integrates input-dependent transformations into conditional diffusion models for structured probabilistic forecasting. ATF uses task-specific features to adapt how it combines information in each forecast. In the axis-wise denoiser, low-rank factors reduce the cost of applying the learned transformations. The resulting operators can be incorporated through either additive aggregation or residual operator composition. While additive aggregation combines individual transformation corrections, residual composition explicitly introduces higher-order interaction terms among transformations. This formulation provides a unified representation for studying individual and compositional transformation effects. We further establish mathematical results characterizing the approximation error associated with omitting higher-order interactions and the stability of the resulting adaptive field. The proposed framework is evaluated through two engineering forecasting applications: global weather forecasting and traffic forecasting.

The remainder of the paper is organized as follows. Section~\ref{sec:related-work} reviews the related work on probabilistic forecasting, spatiotemporal modeling, and ensemble postprocessing. Section~\ref{sec:method} introduces the proposed ATF-based conditional diffusion framework. Section~\ref{sec:analysis} establishes the mathematical properties of the proposed framework. Section~\ref{sec:results} presents the experimental design and two case studies, followed by component and architectural ablation studies. Section~\ref{sec:limitations} discusses the findings and their practical implications, and Section~\ref{sec:conclusion} concludes the paper.

\section{Related work}
\label{sec:related-work}
This section reviews the literature related to probabilistic forecasting and the methodological foundations of the proposed ATF framework. We first discuss probabilistic forecasting approaches with generative residual modeling; we then review spatiotemporal modeling methods. Next, we examine ensemble postprocessing methods that address marginal calibration and the preservation of dependence structures among generated outcomes. Finally, we synthesize these research directions to identify the methodological gaps addressed by the proposed framework. 

\subsection{Probabilistic forecasting with generative residual modeling}
Probabilistic forecasting approaches characterize the uncertainty of future outcomes by estimating conditional predictive distributions or generating ensembles of plausible scenarios from historical observations. Traditional approaches include state-space models, probabilistic neural networks, and multivariate distributional models that explicitly account for dependencies among time series \citep{gneiting2014probabilistic, NEURIPS2018_5cf68969, NEURIPS2019_0b105cf1}. More recently, deep generative models have provided flexible alternatives for representing complex predictive distributions, particularly when future outcomes exhibit high-dimensional spatial or temporal structures.

An important direction in generative probabilistic forecasting models the residuals or forecast errors associated with an existing deterministic prediction. By retaining a reference forecast and generating alternative corrections, these approaches separate the estimation of the central forecast from the modeling of predictive uncertainty. \citet{zheng2024correlated} develop a multivariate probabilistic forecasting approach that explicitly models correlations among forecast errors across time series and forecast steps. In spatial weather forecasting, CorrDiff uses conditional diffusion to generate spatially structured corrections to a baseline forecast, thereby introducing fine-scale variability into the resulting weather fields \citep{Mardani_2025}. ArchesWeatherGen adopts a related residual-correction perspective but uses flow matching to generate corrections to deterministic global weather forecasts \citep{Couairon_2026}. These studies demonstrate the potential of generative residual modeling for producing structured forecast ensembles while retaining information from an existing forecasting system.

Another direction employs conditional generative models to produce future scenarios directly from historical observations. \citet{shen2023icml} introduce a non-autoregressive conditional diffusion model for time series prediction, using observed temporal patterns to guide the reverse diffusion process. DiffSTG extends denoising diffusion to probabilistic spatiotemporal graph forecasting, incorporating road-network information into traffic scenario generation \citep{wen2023diffstg}. Retrieval-augmented diffusion further uses historical sequences similar to the current observations to guide the generation process \citep{liu2024retrieval}. In addition, TSFlow incorporates a Gaussian process prior conditioned on observed sequences, allowing temporal dependence to influence the initial distribution of the generative process \citep{kollovieh2025flow}. Collectively, these methods illustrate different strategies for incorporating historical information into probabilistic generation, ranging from  conditional generation to prior-guided and residual-based modeling.

Despite these advances, the quality of generated forecast scenarios also depends on how information is aggregated across the dimensions of the predicted system. In particular, when a generative model produces corrections to a deterministic forecast, the structure of the correction mechanism can influence how uncertainty is represented across spatial locations, temporal positions, and related variables. This consideration motivates examining the information-mixing operations used within forecasting architectures.

\subsection{Spatiotemporal forecasting modeling}
Spatiotemporal forecasting models employ a variety of information-mixing mechanisms to combine information across variables, temporal positions, and spatial locations. These mechanisms can be broadly categorized into transformations performed within the forecasting architecture and transformations applied to input representations before or during forecasting. The within-model information mixing is commonly implemented through attention, multiscale aggregation, and graph-based propagation. For example, iTransformer treats individual variables as tokens and uses attention to capture cross-variable dependencies \citep{liu2024itransformer}. TQNet also employs attention-based framework to distinguish recurring patterns from input-specific temporal information \citep{lin2025temporalquery}. TimeMixer decomposes temporal patterns into seasonal and trend components and performs information mixing across multiple temporal scales \citep{ICLR2024_a7ac8a21}. For spatially structured systems, graph-based methods aggregate information through relationships among connected nodes. Graph WaveNet learns an adaptive adjacency matrix to capture latent spatial dependencies while using dilated temporal convolutions to model long-range temporal patterns \citep{wu2019graphwavenet}. More generally, structured state-space models provide a complementary formulation for representing information propagation through structured operators \citep{dao2024duality}.

Another related direction focuses on input-dependent transformations, in which information-mixing operations are adjusted according to the current input representation. For example, dynamic Filter Networks generate filtering operations conditioned on the input rather than relying exclusively on fixed filters \citep{debrabandere2016dynamic}. Similarly, attention-based architectures generate input-dependent interaction weights, allowing the contributions of different variables or temporal positions to vary across observations. However, the sensitivity of these operations to input perturbations can depend on architectural properties such as sequence length and normalization \citep{castin2024smooth}. When multiple transformations are applied sequentially, their effects can propagate through subsequent operations, making the resulting interactions more difficult to characterize explicitly.

Information can also be transformed before the forecasting model is applied or represented in a task-specific domain. AdaPTS learns to combine the original variables into new representations that are subsequently forecast by pretrained models \citep{benechehab2025adapts}. SpecSTG uses graph spectral representations to incorporate spatial dependencies and systematic patterns into diffusion-based traffic forecasting \citep{lin2025iclrw-specstg}. These approaches demonstrate that incorporating structural information into the representation can facilitate the modeling of multivariate and spatiotemporal dependencies.

Overall, existing studies provide effective mechanisms for attention-based interaction, multiscale information mixing, graph propagation, and input-conditioned transformations. Nevertheless, explicitly constructing low-rank operators along selected tensor dimensions and analytically characterizing the higher-order interactions induced by their composition represent a different methodological perspective. This motivates the proposed ATF framework, which combines input-dependent, dimension-specific transformations with an explicit operator-based formulation.

\subsection{Ensemble postprocessing methods}
Ensemble postprocessing methods improve probabilistic forecasts after their initial generation by adjusting predictive distributions, ensemble spread, or dependence structures. These methods are particularly important for high-dimensional forecasts because calibration at individual coordinates does not necessarily ensure that the resulting ensemble preserves realistic spatial and temporal relationships. One common strategy separates marginal calibration from dependence modeling. Individual variables or weather regimes are first calibrated, after which the dependence structure is reconstructed using the ranks of the original ensemble. \cite{schefzik2013ensemble} propose a general framework for combining calibrated marginal distributions with an empirical dependence structure extracted from the original ensemble. \cite{Mockert_2024} adopt a related strategy for multivariate subseasonal weather forecasts by calibrating weather regime indices separately and using the original ensemble ranks to organize the calibrated values into multivariate scenarios. These approaches improve marginal predictive distributions while attempting to retain important dependence information from the original forecasts.

Subsequent studies have extended rank-based dependence reconstruction to account for spatial relationships. \cite{Trotta_2024} introduces neighborhood ensemble copula coupling, which incorporates information from neighboring grid points to reduce spatial inconsistencies in the resulting ensemble fields. COBASE similarly separates marginal calibration from dependence reconstruction but uses a fitted statistical model to determine how calibrated values are grouped across ensemble members \citep{Flos_2026}. These approaches highlight the importance of how marginally calibrated values are organized into complete forecast scenarios. A complementary direction directly incorporates spatial or multivariate structure into the postprocessing model. \cite{Siffat_2026} employ convolutional neural networks to calibrate precipitation forecasts and generate spatially correlated ensemble members. \cite{Lakatos_2026} use a graph neural network trained with multivariate scoring rules, including the energy score and variogram score, to account for dependence structures in ensemble weather forecasts. Unlike approaches that primarily reconstruct dependence after marginal calibration, these methods incorporate multivariate information directly into the calibration model or its training objective.

Overall, ensemble postprocessing provides effective tools for improving marginal calibration and modifying the dependence structures of generated forecasts. However, postprocessing operates on forecasts after their initial generation and does not, by itself, characterize how the underlying generative model constructs and combines information across dimensions. This distinction motivates examining the transformation mechanisms within the forecasting model separately from the effects of subsequent ensemble adjustment.

\subsection*{Research gaps}
The reviewed literature highlights several methodological gaps in probabilistic forecasting. Though generative models produce multiple future scenarios and existing spatiotemporal architectures employ attention, multiscale aggregation, and graph-based propagation to capture dependencies, the transformations underlying these operations are often embedded within complex network architectures, making their individual contributions and higher-order interactions difficult to characterize explicitly. Moreover, existing input-dependent operations do not directly address the axis-wise low-rank operator formulation and associated interaction analysis considered in this study. The composition of such transformations also raises questions about approximation error and stability. Meanwhile, ensemble postprocessing modifies marginal distributions and dependence structures after forecast generation, making it important to distinguish the contributions of the generative architecture from those of forecast priors and subsequent ensemble adjustments.

To address these considerations, we propose the Adaptive Transformation Field (ATF), which integrates input-dependent transformations into conditional diffusion models and supports both additive aggregation and residual operator composition. By explicitly representing the transformations and their interactions, ATF provides a structured formulation for examining how information is combined across dimensions. We further establish mathematical results concerning interaction truncation and field stability. Through matched experimental comparisons in weather and traffic forecasting, we also investigate the contribution of the proposed field mechanism separately from the effects of forecasting priors and ensemble postprocessing.

\section{Proposed ATF-based conditional diffusion framework}
\label{sec:method}

\begin{figure}[!htbp]
  \centering
  {\setlength{\unitlength}{0.9\linewidth}%
  \begin{picture}(1,0.375)
    \put(0,0){\includegraphics[width=\unitlength]{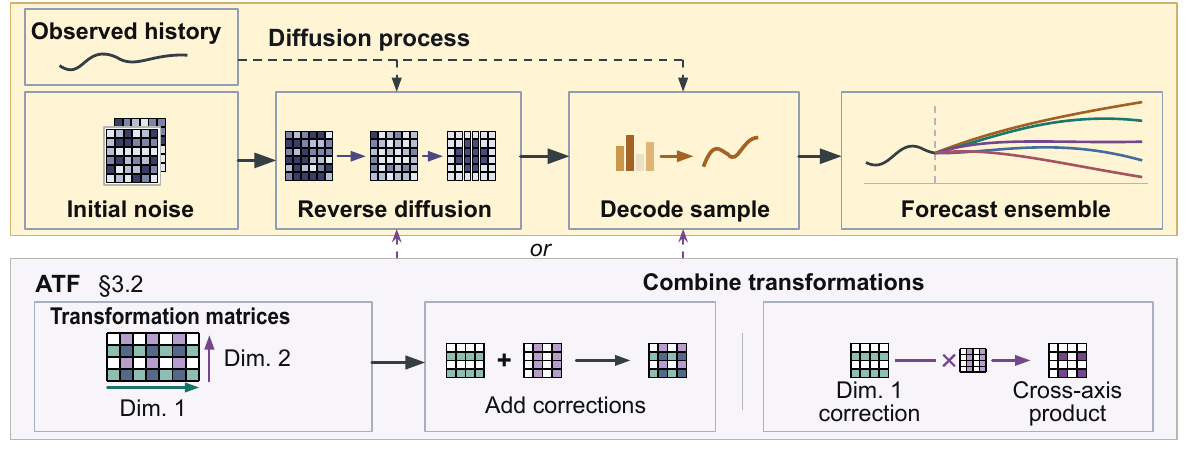}}
    \put(0.039,0.102){\begingroup\setlength{\fboxsep}{0.5pt}%
      \colorbox[HTML]{F4F3F8}{\makebox[0.209\unitlength][l]{%
        \rule[-0.8pt]{0pt}{8pt}\fontsize{8.2}{9}\selectfont\sffamily\bfseries Feature axes}}\endgroup}
    \put(0.811,0.100){\makebox(0,0){\fontsize{8.2}{9}\selectfont\sffamily Axis 2 transformation}}
  \end{picture}}
  \caption{Overall architecture of the proposed ATF-based conditional diffusion framework. The lower panel uses two feature axes to illustrate the two combination rules.}
  \label{fig:atfield-pipeline}
\end{figure}

This section introduces the proposed ATF for conditional diffusion-based structured probabilistic forecasting. We first formulate the forecasting problem and present the conditional diffusion model. We then describe how ATF generates input-dependent transformation matrices and combines them. Next, we explain how ATF is incorporated into the denoiser or the decoder in a diffusion model and describe the associated training and conditional forecast generation procedures. Finally, we provide the computational complexity analysis of the proposed framework.  Figure~\ref{fig:atfield-pipeline} illustrates the overall architecture and its two transformation mechanisms. The framework uses conditional diffusion to generate multiple forecasts from the same historical observations. ATF uses input-dependent transformation matrices to update features in either the denoiser or the decoder. It can add the corrections from individual transformations or compose the transformations to capture interactions among them. By incorporating ATF into the diffusion model, the framework provides an explicit mechanism for modeling structured dependencies across dimensions while preserving the flexibility of conditional generative modeling. Finally, independently sampling the initial noise under the same historical condition enables the generation of an ensemble of plausible future outcomes.

\subsection{Probabilistic forecasting problem and conditional diffusion}
\label{sec:problem}

Given a sequence of high-dimensional historical observations, the objective of structured probabilistic forecasting is to characterize the conditional distribution of future system states and generate multiple outcomes. Let $\mathcal{X}_h\in\RR^{J_1\times\cdots\times J_M}$ denote the observed history tensor data and $\mathcal{X}_f\in\RR^{I_1\times\cdots\times I_M}$ the corresponding future target tensor data. Both tensors share the same $M$ axes, which may represent time, spatial points, sensors, or channels, although their sizes $J_m$ and $I_m$ along each mode $m$ may differ. For example, a forecasting  model can use 12 historical time steps to forecast the next 6 steps, giving the input and target tensors different lengths along the time axis. The forecasting objective is to learn the conditional distribution $p(\mathcal{X}_f\mid\mathcal{X}_h)$, from which multiple future realizations can be generated under the same observed history. Throughout this paper, calligraphic capitals denote tensors, bold lowercase symbols denote vectors, and bold uppercase symbols denote matrices.

We employ a conditional diffusion model to approximate this conditional distribution. More specifically, an encoder $E(\cdot,\cdot)$ first maps the future target and its historical context into a task-specific representation: $\mathbf z_0=E(\mathcal{X}_f, \mathcal{X}_h)$, where $\mathbf z_0$ denotes the clean representation of the future target, expressed as a vector. During training, Gaussian noise is progressively introduced into this representation according to a predefined noise schedule. At diffusion step $t$, the resulting perturbed representation is given by: 
\begin{equation}
 \mathbf z_t=\alpha_t\mathbf z_0+\sigma_t\boldsymbol\epsilon,
 \quad \boldsymbol\epsilon\sim\operatorname{Normal}(\mathbf 0,\mathbf I),
 \quad \alpha_t^2+\sigma_t^2=1.
 \label{eq:forward-process}
\end{equation}
where $\alpha_t$ and $\sigma_t$ control the relative contributions of the clean representation and Gaussian noise, respectively. As the forward diffusion process progresses, the signal contribution gradually decreases while the noise contribution increases. During training, a denoising network learns to estimate the injected noise from the perturbed representation, the historical observations, and the diffusion step. Specifically, the denoising backbone maps these inputs into a structured hidden representation: 
\begin{equation}
    \mathcal{H} = H_{\theta}(\mathbf{z}_t,\mathcal{X}_h,t),
    \label{eq:hidden-representation}
\end{equation}
where $\theta$ denotes the learnable parameters and $H_{\theta}(\cdot)$ denotes the feature-extraction component of the denoising backbone. The resulting hidden tensor $\mathcal{H}$ retains the axes relevant to the task, such as time, space, and feature channels. When ATF is placed in the denoiser, it updates $\mathcal{H}$ before the prediction head estimates the injected noise. Section~\ref{sec:products} describes how ATF is used in the denoiser and in the decoder. At inference, the future target $\mathcal{X}_f$ and its clean encoded representation $\mathbf{z}_0$ are unavailable. Instead, the reverse diffusion process starts from a random noise realization and progressively denoises it conditioned on the historical observations $\mathcal{X}_h$. Upon completion of the reverse process, the resulting representation is passed to a task-specific decoder to generate the future forecast: 
\begin{equation}
\widehat{\mathcal{X}_f} = D(\widehat{\mathbf z}_0,   \mathcal{X}_h),
\label{eq:decoder-output}
\end{equation}
where $D(\cdot,\cdot)$ denotes the task-specific decoder. The last step of the denoising process gives $\widehat{\mathbf z}_0$, which is the model's estimate of $\mathbf{z}_0$, the actual future outcome encoded before noise is added. The decoder then uses this estimate and the observed history to produce one forecast $\widehat{\mathcal{X}_f}$ of the future target $\mathcal{X}_f$. Repeating this procedure with independently sampled initial noise realizations while keeping the historical context fixed produces an ensemble of plausible future outcomes. The resulting ensemble provides a sample-based approximation to the conditional predictive distribution $p(\mathcal{X}_f \mid \mathcal{X}_h)$.

\subsection{Adaptive Transformation Field}
\label{sec:products}
The Adaptive Transformation Field (ATF) introduces an explicit transformation mechanism into conditional diffusion architecture to model dependencies across multiple dimensions of structured data. ATF uses transformation matrices to combine features in the denoiser or the decoder. In the axis-wise denoiser implementation, each matrix acts along a selected axis of the hidden tensor. In the decoder implementation, multiple matrices can act in a shared feature-channel space. To adapt this mixing to the input and keep computation efficient, ATF makes two design choices. First, the transformation matrices are generated dynamically from features associated with the current input representation, allowing their information-mixing patterns to adapt across forecasting instances and diffusion states. Second, low-rank factors reduce the cost of applying the learned axis-wise transformations. The transformations can be incorporated through either additive aggregation or sequential operator composition. While additive aggregation combines the individual transformation corrections, sequential composition additionally introduces higher-order interactions that arise when one transformation acts on the correction produced by another. The following subsections detail the generation of the input-dependent low-rank transformations and the mechanisms for combining them.

\subsubsection{Generating input-dependent low-rank transformations}
\label{sec:compact-maps}

Building on the hidden representation $\mathcal{H}$ defined in Eq.~\eqref{eq:hidden-representation}, the axis-wise denoiser implementation mixes information along selected tensor axes. We use $k$ to refer to the $k$-th transformation in an ATF block. For each $k$, the transformation combines features from different positions in dimension $m_k$, and $\ell_k$ is the length of that dimension. Let $N$ denote the total number of entries in $\mathcal{H}$. When the model applies a transformation, it holds the indices along the other axes fixed. For example, a temporal transformation aggregates information across forecast time steps at a given spatial location, whereas a spatial transformation aggregates information across locations at a given time step. These axis-wise updates can still use matrices generated from information along other axes.

To generate an axis-wise transformation, the denoiser first summarizes features at each position along the selected axis. For a temporal transformation, the feature vectors are aggregated across spatial locations at each time step, producing a summary matrix with one row per temporal position. Similarly, a spatial transformation can be generated from summaries aggregated across temporal positions at each spatial location. More generally, let $\mathbf{S}_k\in\mathbb{R}^{\ell_k\times d}$ denote the feature summary used to construct transformation $k$ for axis $m_k$. Here $d$ is the number of features in each row. The summary matrix may be constructed from the current hidden representation or from features derived from the observed history and a prior forecast, depending on the transformation implementation.

The model then applies two independently parameterized affine projections to $\mathbf{S}_k$ to generate the two low-rank factors for transformation $k$:
\begin{equation}
    \widetilde{\mathbf{P}}_k
    =
\mathbf{S}_k\mathbf{W}_{P,k}+\mathbf{1}_{\ell_k}\mathbf{b}_{P,k}^{\top},
    \quad
    \widetilde{\mathbf{Q}}_k
    =
\mathbf{S}_k\mathbf{W}_{Q,k}+\mathbf{1}_{\ell_k}\mathbf{b}_{Q,k}^{\top},
\end{equation}
where $\mathbf{W}_{P,k}$ and $\mathbf{W}_{Q,k}$ are learnable weight matrices. The vectors $\mathbf{b}_{P,k}$ and $\mathbf{b}_{Q,k}$ are learned biases, and $\mathbf{1}_{\ell_k}$ is a vector of $\ell_k$ ones. After column-wise normalization, the resulting factors are denoted by $\mathbf{P}_k,\mathbf{Q}_k\in\mathbb{R}^{\ell_k\times r_k}$, where $r_k$ is the number of columns in each factor. Consequently, the generated factors adapt to the feature summaries of the current input rather than remaining fixed across forecasting instances. Together, the two factors define the transformation matrix $\mathbf A_k$ for axis $m_k$. To write the update in vector form, let $\mathbf h=\operatorname{vec}(\mathcal H)$, the hidden tensor written as a vector, we have:
\begin{equation}
\begin{aligned}
 \mathbf A_k &= \frac{\gamma_k}{c_k}\mathbf P_k\mathbf Q_k^\top, \quad c_k>0,\\
 \mathbf T_k &= \boldsymbol{\Pi}_k^\top\operatorname{diag}(\mathbf A_k,\ldots,\mathbf A_k)\boldsymbol{\Pi}_k,\\
 \mathbf T_k\mathbf h &= \operatorname{vec}\!\left(\mathcal H\times_{m_k}\mathbf A_k\right),
\end{aligned}
\label{eq:adaptive-factor}
\end{equation}
where $\gamma_k$ controls the transformation strength and $c_k$ normalizes the matrix magnitude. The factors $\mathbf P_k$ and $\mathbf Q_k$ each have $r_k$ columns, so their scaled product $\mathbf A_k$ has rank at most $r_k$. To apply $\mathbf A_k$ to the full feature vector $\mathbf h$, the permutation matrix $\boldsymbol{\Pi}_k$ first groups entries that differ only along axis $m_k$ and places them in index order. The block-diagonal matrix then applies one copy of $\mathbf A_k$ to each of the $N/\ell_k$ groups, and $\boldsymbol{\Pi}_k^\top$ restores the original order. To keep the notation concise, we write these three steps as a single matrix product. In vector form, the same transformation is written as $\mathbf T_k\mathbf h$, where $\mathbf T_k$ is an $N\times N$ matrix. Equivalently, we apply $\mathbf A_k$ along axis $m_k$ of the hidden feature tensor $\mathcal H$ defined in Eq.~\eqref{eq:hidden-representation} and flatten the resulting mode-$m_k$ product $\mathcal H\times_{m_k}\mathbf A_k$.

To compute this update efficiently, we apply the factors of $\mathbf A_k$ directly to one group of features at a time. For a feature vector $\mathbf v$ obtained by varying the index along axis $m_k$ of $\mathcal H$, the two successive projections give:
\begin{equation}
\mathbf{A}_k\mathbf{v}
=
\frac{\gamma_k}{c_k}
\mathbf{P}_k
\left(\mathbf{Q}_k^\top\mathbf{v}\right).
\label{eq:factorized-map}
\end{equation}

This factorized implementation reduces the storage requirement from $O(\ell_k^2)$ to $O(\ell_k r_k)$ and avoids explicitly forming the full transformation matrix. The first projection maps each group of features to $r_k$ dimensions, and the second restores its original length $\ell_k$. The resulting correction therefore has the same shape as $\mathcal H$ and can be added to the original features or passed to another transformation.

\subsubsection{Combining transformations}
\label{sec:combining-maps}

After constructing the dimension-specific transformation matrices, ATF combines their effects to update the hidden representation. We consider two ways to combine transformations, additive aggregation and sequential composition. The former combines individual transformation corrections independently, whereas the latter applies transformations sequentially, allowing one transformation to act on the output of another and thereby introduce higher-order interaction terms. As defined in Eq.~\eqref{eq:adaptive-factor}, the two matrices $\mathbf T_1$ and $\mathbf T_2$ act on the full feature vector $\mathbf h$ by applying $\mathbf A_1$ and $\mathbf A_2$ along their respective axes. Their unweighted residual product expands as:
\begin{equation}
 (\mathbf I+\mathbf T_2)(\mathbf I+\mathbf T_1)\mathbf h
 =\mathbf h+\mathbf T_1\mathbf h+\mathbf T_2\mathbf h
 +\mathbf T_2\mathbf T_1\mathbf h.
 \label{eq:two-transformation-product}
\end{equation}

To illustrate the interaction represented by the last term in Eq. \eqref{eq:two-transformation-product}, let $\mathbf T_1$ act along temporal dimension and $\mathbf T_2$ along spatial dimension. Here, $\mathbf A_1$ weights features from different time steps, and $\mathbf A_2$ weights the resulting corrections from different spatial positions. Let $\tau$ index time steps and $i$ index spatial positions. With the other feature indices fixed, $h_{\tau,i}$ denotes the entry of $\mathbf h$ corresponding to time step $\tau$ and spatial position $i$ in $\mathcal H$. The temporal transformation first produces a correction $u_{\tau,i}$ at each position. The spatial transformation then mixes those corrections across positions, giving:
\begin{equation}
 u_{\tau,i}=
 \sum_{\tau'}(\mathbf A_1)_{\tau,\tau'}h_{\tau',i},
 \quad
 (\mathbf T_2\mathbf T_1\mathbf h)_{\tau,i}=
 \sum_{i'}(\mathbf A_2)_{i,i'}u_{\tau,i'}.
 \label{eq:time-space-interaction}
\end{equation}

Thus, a correction computed from several times at one spatial position can
contribute to the update at another position. Let $K$ be the number of transformations. A subset $S=\{k_1<\cdots<k_q\}$ of their indices defines the ordered product
$\mathbf T_S=\mathbf T_{k_q}\cdots\mathbf T_{k_1}$, with the rightmost operator acting first. Several transformations can act along the same axis. For data organized as a graph, a transformation along the node axis can update each node using features from its neighbors. To combine these $K$ transformations, the field assigns a weight to each individual correction and allows each interaction term to have its own weight:
\begin{equation}
 \Phi(\mathbf h)=
 \left[\mathbf I+\sum_{k=1}^K w_k\mathbf T_k
 +\sum_{|S|\ge2}g_S\mathbf T_S\right]\mathbf h,
 \label{eq:gated-product}
\end{equation}
where the weights $w_k$ determine the contribution of each individual correction,
while $g_S$ determines how much the corresponding interaction contributes.
Setting all $g_S$ to zero gives the additive form. Setting
$g_S=\prod_{k\in S}w_k$ gives the weighted residual product, with the ordinary
residual product recovered when all $w_k=1$. More generally, the field can learn the interaction weights separately from the individual weights. To limit the number of parameters, several interaction terms can share a bounded gate. This separation lets the field start in its additive form with zero interaction weights and then introduce interactions by adjusting those weights during training.

We write $\Phi(\mathbf h)$ when the model parameters $\theta$ and diffusion step $t$ are understood. The combination rule in Eq.~\eqref{eq:gated-product} can be used in either the denoiser or the decoder, as shown in Figure~\ref{fig:atfield-pipeline}. When the denoiser uses this rule, ATF updates hidden features that already incorporate the observed history $\mathcal X_h$ and the diffusion step $t$. The denoiser's prediction head $R_\theta(\cdot)$ then uses the final features to produce the noise estimate $\widehat{\boldsymbol{\epsilon}}_t$. When the rule is used in the decoder, diffusion first samples the entries of small transformation matrices in a shared feature-channel space. These matrices mix feature channels at each grid point. The decoder combines their effects to produce the forecast $\widehat{\mathcal{X}_f}$. This decoding step is shown in Eq.~\eqref{eq:decoder-output}. Both implementations rely on noise estimates during reverse diffusion. The next subsection explains how the denoiser learns to predict the noise and how its predictions guide sampling.

\subsection{Model training and conditional forecast generation}
\label{sec:diffusion}

During training, the target encoder first produces $\mathbf z_0=E(\mathcal X_f,\mathcal X_h)$. The forward process in Eq.~\eqref{eq:forward-process} then adds Gaussian noise to obtain $\mathbf z_t$. The full denoiser $f_\theta$ returns the noise estimate from its prediction head $R_\theta$, giving $\widehat{\boldsymbol{\epsilon}}_t=f_\theta(\mathbf z_t,\mathcal X_h,t)$. To measure how closely the prediction matches the added noise, we use a nonnegative diagonal mask $\mathbf W_{\mathrm{loss}}$ to weight the squared error at each entry. We then divide the sum of these weighted errors by $Z_{\mathrm{loss}}=\max(\operatorname{tr}(\mathbf W_{\mathrm{loss}}),1)$, where $\operatorname{tr}(\mathbf W_{\mathrm{loss}})$ is the sum of the weights. The lower bound of one keeps the denominator positive even when all weights are zero. The training objective combines this normalized error with the auxiliary losses:
\begin{equation}
 L_{\mathrm{train}}=\E\left[\frac{\|\mathbf W_{\mathrm{loss}}^{1/2}(\boldsymbol\epsilon-\widehat{\boldsymbol{\epsilon}}_t)\|_2^2}{Z_{\mathrm{loss}}}\right]
 +\lambda_{\rm rec}L_{\rm rec}
 +\lambda_{\rm task}L_{\rm task}
 +\lambda_{\rm reg}L_{\rm reg},
 \label{eq:diffusion-objective}
\end{equation}
where the first term measures how well the denoiser predicts the added noise, averaged over training examples, diffusion steps, and noise draws. Since the denoised representation is used to make a forecast, the objective also penalizes reconstruction and task-specific prediction errors. A regularization term controls the representation used to make those predictions. The $\lambda$ coefficients determine how much each of these additional terms contributes to the objective.

To make a forecast, we start with random noise and use only past observations to guide denoising. We therefore use the target encoder $E$, which converts the actual outcomes into the representation we add noise to, only during training. At each step $t$, we use the predicted noise $\widehat{\boldsymbol{\epsilon}}_t$ to estimate the clean representation as:
$\widehat{\mathbf z}_{0\mid t}=(\mathbf z_t-\sigma_t\widehat{\boldsymbol{\epsilon}}_t)/\alpha_t$.
To advance to step $t'<t$ in the reverse process, we combine these estimates using the deterministic implicit update:
\begin{equation}
 \mathbf z_{t'}=\alpha_{t'}\operatorname{clip}(\widehat{\mathbf z}_{0\mid t})
             +\sigma_{t'}\widehat{\boldsymbol{\epsilon}}_t.
 \label{eq:reverse-step}
\end{equation}

We repeat this update using the clipping range specified for the task. Once denoising is complete, the decoder converts the resulting representation into one forecast. Because the updates are deterministic,
we start from a fresh noise sample for each forecast while keeping the observed history fixed.

\subsection{Computational complexity}
\label{sec:complexity}

Low-rank factorization reduces the cost of ATF transformations that act along a selected tensor axis. Consider a hidden tensor containing $N$ entries and a transformation acting along a dimension of length $\ell_k$. Applying the factorized transformation through $\mathbf Q_k^\top$ and $\mathbf P_k$ requires $O(Nr_k)$ arithmetic operations, while storing the two factor matrices requires $O(\ell_k r_k)$ memory. In contrast, explicitly forming and storing the full $\ell_k\times\ell_k$ transformation matrix requires $O(\ell_k^2r_k)$ operations for matrix construction and $O(\ell_k^2)$ additional storage. Applying the resulting full matrix to the hidden tensor further requires $O(N\ell_k)$ operations. Thus, when $r_k\ll\ell_k$, the factorized implementation avoids the computational and storage costs associated with explicitly constructing the full transformation matrix.

For a sequence of $K$ residual transformations, the weighted residual product can be evaluated through successive factorized updates without explicitly expanding all higher-order interaction terms. This requires applying the $K$ transformations sequentially, rather than separately evaluating the exponentially growing set of terms in the full expansion. This computational advantage applies when the interaction coefficients follow the corresponding product structure. When higher-order interaction coefficients are learned independently, the associated terms generally require separate evaluation to preserve their individual weights.

For the decoder implementation, let $d_{\mathrm{ch}}$ be the number of feature channels in the shared feature space. Suppose diffusion operates on $K$ matrices of size $d_{\mathrm{ch}}\times d_{\mathrm{ch}}$. The diffusion state then contains $O(Kd_{\mathrm{ch}}^2)$ entries, while composing the matrices sequentially requires $O(Kd_{\mathrm{ch}}^3)$ operations. Applying the resulting transformation to an $H'\times W'$ feature grid requires $O(d_{\mathrm{ch}}^2H'W')$ operations. If additional graph-based propagation is performed across all pairs of $N_{\mathrm{nodes}}$ nodes, its computational cost is $O(CTN_{\mathrm{nodes}}^2)$ for $C$ feature channels and $T$ temporal positions. The overall computational cost of forecast generation also depends on the number of denoising steps and ensemble members, as well as the feature-extraction backbone and generation of the transformation matrices. Therefore, parameter count alone does not fully characterize the computational requirements of ATF.

\section{Mathematical properties and implications}
\label{sec:analysis}

In this section, we first identify the interactions that arise
when the operators are composed and bound the error from omitting those interactions. We then examine how the field's output responds to changes in its input. The bounds use the Euclidean norm for vectorized tensors and the induced operator norm for operators. The latter gives the largest factor by which an operator can amplify a vector. After analyzing the field, we turn to the sampled forecasts and examine how postprocessing changes the ensemble.

\subsection{Interaction terms and first-order approximation}

Composing residual transformations produces individual corrections and interaction terms from applying two or more transformations in sequence. The first-order field keeps the individual corrections. For fixed generated operators, we can bound the error from omitting their
interactions.

\begin{proposition}[Expansion and truncation]
\label{prop:truncation}
For fixed linear operators $\mathbf T_1,\ldots,\mathbf T_K$, define the
composed field $\mathbf F=\prod_{k=K}^1(\mathbf I+\mathbf T_k)$ and its first-order
approximation $\mathbf F_1=\mathbf I+\sum_k\mathbf T_k$. Then
$\mathbf F=\mathbf I+\sum_{S\ne\varnothing}\mathbf T_S$. Let
$a_k$ denote an upper bound on $\opnorm{\mathbf T_k}$. For the fixed operators here, we use $a_k=\opnorm{\mathbf T_k}$ and set $a_\Sigma=\sum_k a_k$. The approximation
error satisfies
\begin{equation}
 \opnorm{\mathbf F-\mathbf F_1}
 \le\prod_k(1+a_k)-1-\sum_k a_k
 \le e^{a_\Sigma}-1-a_\Sigma.
 \label{eq:truncation-bound}
\end{equation}
For the gated field, removing only the higher-order sum instead gives
the bound $\sum_{|S|\ge2}|g_S|\prod_{k\in S}a_k$.
\end{proposition}
\begin{proof}
Expansion selects either the identity or the operator from each factor. Subtracting $\mathbf F_1$ removes the identity and all terms containing a single operator. Each remaining product contains at least two operators, and their norms
are bounded by the products of the factor norms. Summing gives the first inequality; $1+a\le e^a$ gives the second. Including each gate's absolute value gives the gated bound.
\end{proof}

For small updates, this upper bound is quadratic to leading order in $a_\Sigma$. Thus, the first-order field closely approximates the composed field when the updates are small. This approximation holds the operators fixed; it is not a Taylor approximation of the entire adaptive network. It also does not establish that keeping the interaction terms improves prediction accuracy. The presence of interactions does not necessarily make their order important. Fixed operators acting on different tensor axes commute, so exchanging their order leaves the result unchanged. Their products still combine corrections across axes. However, order can matter when operators do not commute, as can occur in a shared channel space or when learned node mixing is combined with graph propagation.

\subsection{Stability with adaptive factors}

For the stability analysis, we ask how the field's output changes when its input features change. The input can affect the output in two ways. It changes the features passed to the operators and can also change the operators and their weights. To account for both effects in one bound, we write
$\omega_{\{k\}}=w_k$ for the weight of a single transformation and $\omega_S=g_S$ for the weight of an interaction between two or more transformations.

\begin{assumption}
\label{ass:stability}
Consider a domain $\Omega\subset\RR^N$ where $\vnorm{\mathbf h}\le R$.
Each operator satisfies $\opnorm{\mathbf T_k(\mathbf h)}\le a_k$ for every $\mathbf h\in\Omega$ and is
$L_k$-Lipschitz in operator norm. Each coefficient satisfies
$|\omega_S(\mathbf h)|\le b_S$ and has Lipschitz constant $L_S^{\mathrm{coef}}$. To isolate the effect of changes in input features, we hold the context and diffusion step fixed.
\end{assumption}

The size bounds limit the operators and gates themselves. The Lipschitz constants limit their response to feature changes. Both enter the following bound.

\begin{proposition}[Adaptive-field stability]
\label{prop:stability}
Under Assumption~\ref{ass:stability}, define the constants
\begin{align}
 C_{\mathrm{stab}}&=1+\sum_{S\ne\varnothing}b_S\prod_{k\in S}a_k,\label{eq:stability-C}\\
 D_{\mathrm{stab}}&=\sum_{S\ne\varnothing}\left[
 L_S^{\mathrm{coef}}\prod_{k\in S}a_k+
 b_S\sum_{k\in S}L_k\prod_{k'\in S\setminus\{k\}}a_{k'}\right].
 \label{eq:stability-D}
\end{align}
For any $\mathbf h,\mathbf h'\in\Omega$, the field in
Equation~\ref{eq:gated-product} satisfies
$\vnorm{\Phi(\mathbf h)-\Phi(\mathbf h')}
\le(C_{\mathrm{stab}}+R D_{\mathrm{stab}})\vnorm{\mathbf h-\mathbf h'}$.
\end{proposition}
\begin{proof}
Write $\Phi(\mathbf h)=\mathbf G(\mathbf h)\mathbf h$, where $\mathbf G(\mathbf h)$ is
the operator in brackets in Equation~\ref{eq:gated-product}. To compare
two ordered products, change one factor at a time. Applying the size
and Lipschitz bounds then gives
\[
 \opnorm{\mathbf G(\mathbf h)-\mathbf G(\mathbf h')}\le D_{\mathrm{stab}}\vnorm{\mathbf h-\mathbf h'},
 \qquad \opnorm{\mathbf G(\mathbf h)}\le C_{\mathrm{stab}}.
\]
Next, add and subtract $\mathbf G(\mathbf h)\mathbf h'$ when comparing the two
field outputs. The triangle inequality and $\vnorm{\mathbf h'}\le R$
give the result.
\end{proof}

The two terms in $C_{\mathrm{stab}}+R D_{\mathrm{stab}}$ have different roles. The term $C_{\mathrm{stab}}$ bounds the effect of changing the features while keeping the generated operator fixed. The additional term $R D_{\mathrm{stab}}$ accounts for changes in the operators and gates themselves. Even an operator with a small norm can change sharply with its input, so the bound also needs to control that response. This result requires all the stated bounds, whose values have not been measured for every trained model. Moreover, it concerns one field evaluation with both the context and diffusion step held fixed. 

\subsection{What ensemble postprocessing changes}
\label{sec:ensemble-properties}

After generation, an ensemble can be adjusted without changing the
learned field. We therefore analyze postprocessing separately. As a
general example, consider a shared shift and rescaling at one coordinate.
Let $x_s$ be the scalar value of member $s$ and
$\bar x=M_{\mathrm{ens}}^{-1}\sum_s x_s$ the mean of $M_{\mathrm{ens}}$ members. Using the same
$\delta,\lambda$ for every member gives
\begin{equation}
 x'_s=x_s+\delta+(e^\lambda-1)(x_s-\bar x),
 \label{eq:calibration}
\end{equation}
where $\delta$ controls the common shift, while $e^\lambda>0$ controls
the spread around the mean.

\begin{proposition}[Mean, spread, and order under calibration]
\label{prop:calibration}
For fixed $\delta,\lambda$ shared across at least two members at a
coordinate, Equation~\ref{eq:calibration} gives
$\bar x'=\bar x+\delta$ and
$\widehat{\operatorname{Var}}(x')=e^{2\lambda}
\widehat{\operatorname{Var}}(x)$. It also preserves the ordering of
member values at that coordinate.
\end{proposition}
\begin{proof}
Rewrite $x'_s=\bar x+\delta+e^\lambda(x_s-\bar x)$.
Averaging this expression gives the new mean. Subtracting that mean
shows that every centered value is multiplied by $e^\lambda$. The
variance is therefore multiplied by $e^{2\lambda}$. Because the scale
is positive, the member ordering is unchanged.
\end{proof}

These identities describe how the correction changes numerical values. However, they do not guarantee calibrated coverage. Prediction intervals must still be checked to see whether they contain observed outcomes at the stated frequency. Postprocessing can also change which values appear together in a forecast. This step, called recoupling, reassigns the existing values among ensemble members at each coordinate. At coordinate $j$, a permutation $\pi_j$ gives member $s$ the value of original member $\pi_j(s)$, so $x'_{s,j}=x_{\pi_j(s),j}$. Each coordinate therefore retains all its original values. Since the permutation can differ across coordinates, a single
forecast can now combine values from several original members.

\section{Case study}
\label{sec:results}

We evaluate the proposed ATF framework through two case studies involving distinct engineering forecasting problems: (1) global weather forecasting using the ERA5 dataset \citep{rasp2024weatherbench2}; and (2) traffic forecasting using the METR-LA dataset \citep{li2018dcrnn}. The experiments examines three aspects of the proposed framework: probabilistic forecasting performance, the contributions of individual model components, and the effects of alternative transformation architectures. In addition to quantitative evaluations, we also analyze individual ensemble realizations to illustrate the diversity of plausible future outcomes generated from the same historical observations.

\subsection{Experimental design and evaluation}
\label{sec:statistics}

\subsubsection{Experimental design}
The two case studies follow a common evaluation protocol. At each forecast origin, historical observations are used to condition the reverse diffusion process, producing an ensemble of future realizations. Each ensemble is evaluated against the corresponding observed outcome, and the resulting scores are aggregated across forecast origins. For benchmark comparisons, we use a fixed test set for each case study. Both test sets had been examined during development; therefore, the reported results should not be interpreted as evaluations on fully untouched holdout sets. We report a single score for results based on one evaluation. When results come from training seeds 37, 73, and 101, we report the mean $\pm$ sample standard deviation to show how much a method's scores vary across runs. To quantify uncertainty in the score difference between two methods, we report intervals from paired comparisons where available. In addition, both the weather forecasting study and the traffic forecasting study use conditional diffusion and input-dependent transformations to generate alternative corrections to a deterministic forecast. Figure~\ref{fig:atfield-pipeline} shows where the transformations
can be combined. The ERA5 decoder adds individual corrections from
transformations in a shared feature-channel space. The METR-LA
denoiser also includes interaction terms formed by composing transformations along the time and sensor axes. These terms let a temporal correction at one sensor inform the update at another.
To assess the contribution of the field itself, we compare it with the
same three types of architectural controls under matched conditions
within each task (Section~\ref{sec:controlled-results}).

\subsubsection{Evaluation metrics}
\label{sec:evaluation-metrics}

This subsection introduces the model evaluation metrics. We score each ensemble against the observations both at individual coordinates and as a complete forecast. For one forecast origin, let $\mathbf y$ be the observed outcome and $\mathbf x_1,\ldots,\mathbf x_{M_{\mathrm{ens}}}$ the ensemble members, all written as vectors. The index $j$ identifies a forecast coordinate, and $\sum_{s\ne r}$ sums over all ordered pairs of distinct members. We first assess the predicted distribution at each coordinate with the continuous ranked probability score (CRPS). For coordinate $j$, the fair estimator is calculated as:
\begin{equation}
\label{eq:eval-fair-crps}
\mathrm{CRPS}_{\mathrm{fair}}(j)
=\frac{1}{M_{\mathrm{ens}}}\sum_{s=1}^{M_{\mathrm{ens}}}|x_{s,j}-y_j|
-\frac{1}{2M_{\mathrm{ens}}(M_{\mathrm{ens}}-1)}\sum_{s\ne r}|x_{s,j}-x_{r,j}|,
\end{equation}
where the first term measures how far the members are from the observed value, while the second accounts for their spread. We average the scores across forecast coordinates and origins, weighting ERA5 grid points by the cosine of latitude and using valid speed observations for METR-LA.

Since CRPS scores each coordinate separately, we also use the energy score to compare complete fields or trajectories. It extends the same distance comparison to the entire forecast. For a distance $d_{\mathrm{RMS}}$ between complete outcomes, the fair estimator is calculated as:
\begin{equation}
\label{eq:eval-fair-energy}
\mathrm{ES}_{\mathrm{fair}}
=\frac{1}{M_{\mathrm{ens}}}\sum_{s=1}^{M_{\mathrm{ens}}}d_{\mathrm{RMS}}(\mathbf{x}_s,\mathbf{y})
-\frac{1}{2M_{\mathrm{ens}}(M_{\mathrm{ens}}-1)}\sum_{s\ne r}d_{\mathrm{RMS}}(\mathbf{x}_s,\mathbf{x}_r),
\end{equation}
where $d_{\mathrm{RMS}}$ is the root-mean-square difference across forecast coordinates. We use cosine-of-latitude weights for ERA5 and include all valid sensor and lead-time entries together for METR-LA. We then average the score across forecast origins.

For ERA5, we also use the variogram score to examine how well the ensemble captures differences between pairs of coordinates. Let $P_{\mathrm{pairs}}$ be the fixed set of coordinate pairs. For each $(i,j)\in P_{\mathrm{pairs}}$, let $\Delta_{s,ij}=|x_{s,i}/a_i^{\mathrm{scale}}-x_{s,j}/a_j^{\mathrm{scale}}|^{1/2}$, with scales $a_i^{\mathrm{scale}}$ and $a_j^{\mathrm{scale}}$ estimated from validation residuals by variable and lead time. We compute $\Delta_{y,ij}$ in the same way from the observed field. The fair variogram score is defined as:
\begin{equation}
\label{eq:eval-fair-variogram}
\mathrm{VS}_{\mathrm{fair}}
=\frac{1}{|P_{\mathrm{pairs}}|}\sum_{(i,j)\in P_{\mathrm{pairs}}}
\left[(\overline{\Delta}_{ij}-\Delta_{y,ij})^2
-\frac{\widehat{\operatorname{Var}}_s(\Delta_{s,ij})}{M_{\mathrm{ens}}}\right],
\end{equation}
where $\overline{\Delta}_{ij}$ is the mean across members and $\widehat{\operatorname{Var}}_s$ is their sample variance. The variance term provides the finite-ensemble correction. We weight pairs equally across the fixed set, which contains spatial, temporal, and cross-variable pairs, and average the resulting score across forecast origins.

For METR-LA, we complement the ensemble scores with the mean absolute error (MAE) of a single traffic forecast. Let $\widehat y_{n,j}$ be the ensemble median at sensor and lead-time coordinate $j$ for forecast origin $n$, and let $V_{\mathrm{valid}}$ contain all valid origin-coordinate pairs. Then, 
\begin{equation}
\label{eq:eval-median-mae}
\mathrm{MAE}=\frac{1}{|V_{\mathrm{valid}}|}\sum_{(n,j)\in V_{\mathrm{valid}}}
|\widehat y_{n,j}-y_{n,j}|.
\end{equation}


\subsection{Case study one: weather forecasting}
\label{sec:era5}

We first evaluate the proposed framework for weather forecasting using the ERA5 dataset. Each weather field contains 14 atmospheric variables defined on a $32\times64$ global grid. The model uses 4 consecutive historical fields sampled at 6-hour intervals and generates 8 ensemble members, each predicting the next 4 fields. The model is trained using data before 2018, with the 2018--2019 period used for model selection and calibration, and evaluated on the 2022 benchmark period. All input and target variables are normalized using statistics estimated exclusively from the training period. For a fair comparison, our proposed ATF and the baselines reported in Table~\ref{tab:cross-domain-results} share the same pretrained and frozen convolutional neural network (CNN) backbone. Using the frozen backbone, the weather system first produces a deterministic forecast from the observed history. For each sample, the decoder applies these matrices in a shared feature-channel space and sums their corrections. During sampling, the entries of the estimated residual matrices are clipped to $[-0.6,0.6]$ at each step to prevent extreme residual. The resulting corrections are added to the deterministic forecast to construct individual ensemble members. These corrections let ATF adapt each forecast to the observed weather. Two forecasts issued in the same season can start from different pressure patterns. ATF uses those differences to generate a set of corrections for each forecast. It combines the learned corrections with historical errors to retain recurring spatial patterns across the grid.

\begin{table}[!htbp]
  \centering
  \caption{Benchmark comparisons for the two case studies. Values reported with $\pm$ represent the mean and sample standard deviation over three seeds; all other values are from single frozen evaluations. $\dagger$ identifies the ERA5 post-freeze conditional reference selected on validation.}
  \label{tab:cross-domain-results}
  \small
  \setlength{\tabcolsep}{2.5pt}
  \renewcommand{\arraystretch}{1.06}
  \begin{tabular*}{\textwidth}{@{\extracolsep{\fill}}lccc@{}}
    \toprule
    \multicolumn{4}{@{}c}{\textbf{ERA5}} \\
    \midrule
    Method
      & Fair CRPS $\downarrow$
      & Fair Energy $\downarrow$
      & Fair Variogram $\downarrow$ \\
    \midrule
    Pointwise Gaussian
      & 0.086354 & 0.143320 & 0.126535 \\
    Full-field residual bootstrap
      & 0.086236 & 0.143344 & 0.114685 \\
    Seasonal residual bootstrap$^\dagger$
      & 0.085037 & 0.142789 & 0.111533 \\
    Matched conventional diffusion
      & $0.087083 \pm 0.000040$
      & $0.144588 \pm 0.000041$
      & $0.115005 \pm 0.000085$ \\
    \textbf{ATF (ours)}
      & $\mathbf{0.084934 \pm 0.000012}$
      & $\mathbf{0.142665 \pm 0.000041}$
      & $\mathbf{0.111074 \pm 0.000031}$ \\
    \midrule
    \multicolumn{4}{@{}c}{\textbf{METR-LA}} \\
    \midrule
    Method
      & Fair CRPS $\downarrow$
      & Energy score $\downarrow$
      & Predictive-median MAE $\downarrow$ \\
    \midrule
    Persistence
      & --- & --- & 4.3179 \\
    STAEformer
      & --- & --- & \textbf{2.9633} \\
    Conventional diffusion
      & 2.2461 & 3.7621 & 3.0678 \\
    \textbf{ATF (ours)}
      & \textbf{2.2163} & \textbf{3.7107} & 3.0448 \\
    \bottomrule
  \end{tabular*}
\end{table}
\FloatBarrier 

As shown in Table~\ref{tab:cross-domain-results}, ATF achieves the lowest reported CRPS, energy score, and variogram score among the evaluated methods on the ERA5 dataset. The lower CRPS score indicates improved marginal predictive accuracy at individual grid points, suggesting that the input-dependent transformations adapt the forecast corrections to the prevailing weather conditions. The improvement in energy score further indicates better agreement between the generated weather fields and the observations when evaluated jointly across the forecast domain. In addition, the lower variogram score suggests better agreement with observed differences between pairs of grid points, such as the pressure contrast between a low-pressure center and its surroundings. These results indicate that the ATF-based forecasting system improves several aspects of probabilistic forecast quality relative to the evaluated benchmarks.

\begin{figure}[!htbp]
\centering
\includegraphics[width=0.8\linewidth]{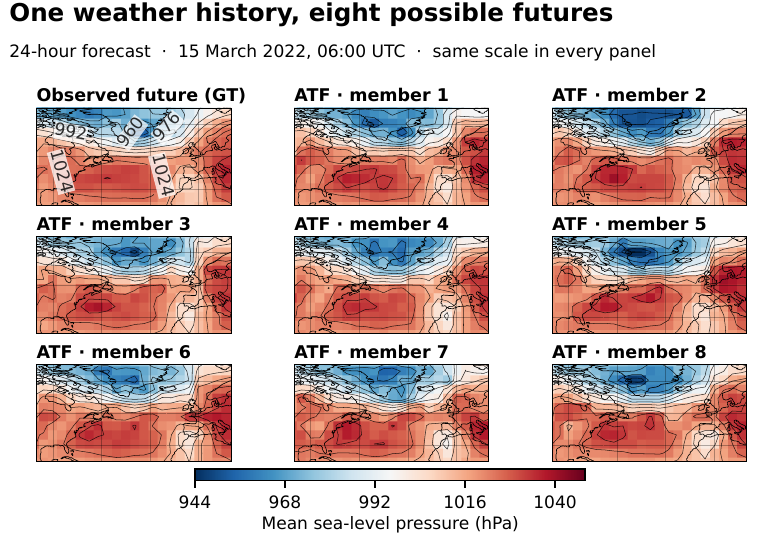}
\caption{Eight weather forecasts from the same observation. The upper-left panel shows the ERA5 reference and the other panels show eight ATF generated members at a 24-hour lead. Colors and contours show mean sea-level pressure on a common scale. The low-pressure system in the last context field determines the North Atlantic view.}
\label{fig:era5-multiple-futures}
\end{figure}

Figure~\ref{fig:era5-multiple-futures} presents eight 24-hour forecasts for a selected North Atlantic weather event. All ensemble members capture a similar large-scale pressure pattern, including a low-pressure system near Greenland and relatively higher pressure farther south. However, they differ in the spatial extent and intensity of the low-pressure system. For example, member 2 exhibits a more spatially extended low-pressure region, whereas member 5 produces a more concentrated low-pressure center. These differences illustrate how the ensemble represents uncertainty in the location, extent, and intensity of the predicted weather system while maintaining a broadly consistent large-scale pattern. The case was selected based on pressure gradients in the observed historical fields, and all eight ensemble members are displayed.
\FloatBarrier 

\subsection{Case study two: traffic forecasting}
\label{sec:metr-la}

We next evaluate the proposed framework on the METR-LA traffic dataset, which contains traffic-speed measurements collected every five minutes from 207 loop detectors in the Los Angeles highway network \citep{li2018dcrnn}. Following the standard chronological data split, we use the preceding 12 time steps to forecast the subsequent 12 steps. A pretrained and frozen STAEformer model \citep{Liu_2023} provides the deterministic forecast prior. Both STAEformer and the residual denoiser receive weekly historical context. Within the denoiser, ATF applies low-rank transformations along the forecast-time and sensor dimensions to adaptively aggregate information across these dimensions. Graph propagation additionally incorporates the connectivity structure of the sensor network. The denoiser is trained to predict the injected noise and reconstruct forecast residuals with a masked smooth-$L_1$ loss that excludes missing targets. During inference, we generate an ensemble of 20 members using 50 reverse-diffusion steps per member. At each step, the estimated normalized speed residuals are clipped to $[-5,5]$.

On METR-LA, ATF achieves lower CRPS, energy score, and ensemble-median MAE than the conventional residual diffusion baseline (Table~\ref{tab:cross-domain-results}). The lower CRPS indicates improved marginal predictive accuracy across individual sensors and forecast lead times. The reduction in energy score further suggests better agreement between the generated multivariate traffic trajectories and the observed outcomes when evaluated jointly across the sensor network and forecast horizon. These results are consistent with the use of transformations along both the forecast-time and sensor dimensions, together with graph-based information propagation. However, the improvement in ensemble-median MAE is relatively modest. Although ATF achieves a lower median MAE than conventional residual diffusion, its MAE remains 0.0815 mph higher than that of the deterministic STAEformer prior. This indicates that improvements in probabilistic forecast quality do not necessarily translate into better point prediction accuracy relative to the underlying deterministic model.

\begin{figure}[!htbp]
\centering
\includegraphics[width=0.9\linewidth]{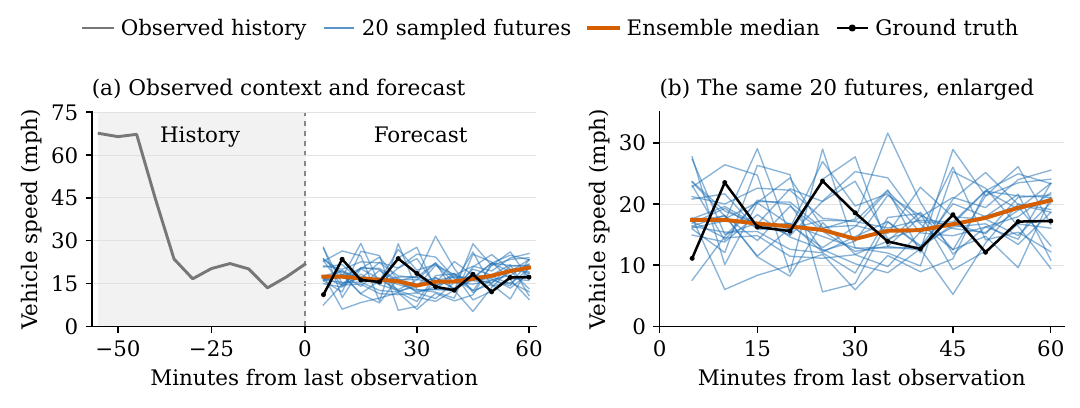}
\caption{Twenty traffic forecasts generated from the same historical input. (a) Observed history and all ATF members at a selected sensor. (b) Enlarged view of the forecast period. Thin lines show individual members, the thick line marks their point-wise median, and filled circles mark the observed future. The sensor was selected by training-period speed variability. This example uses the frozen benchmark checkpoint.}
\label{fig:metr-forecasts}
\end{figure}

Figure~\ref{fig:metr-forecasts} presents an example forecast at a sensor where the observed history ends with a sharp decline in traffic speed. The ensemble median maintains the low-speed state, misses several short-lived increases in the observed speed, and overestimates the subsequent recovery. In contrast, individual ensemble members exhibit recoveries with varying magnitudes and timing, reflecting alternative possible evolutions of traffic conditions. The observed speed lies within the ensemble range at 11 of the 12 forecast lead times, with the observed dip at the 50-minute lead falling slightly below the range. All 20 ensemble members are displayed for a forecast origin selected before visualization.

\subsection{Ablation studies}
\label{sec:ablations}

The case studies evaluate the performance of the complete forecasting systems, which combine the proposed mechanism with deterministic forecast priors and task-specific ensemble construction procedures. To further examine the sources of predictive performance, we conduct two complementary ablation analyses. First, component ablations remove selected components from the complete forecasting systems to assess their contributions to overall forecasting performance. Second, matched architectural comparisons retrain controlled variants under comparable conditions to isolate the contribution of the ATF architecture from other components of the forecasting pipeline.

\subsubsection{Component ablations}

As shown in Table~\ref{tab:era5-system-ablation}, removing any of the three components leads to deterioration across the reported evaluation metrics for ERA5, even after separately tuning the ensemble spread for each control. Removing the field module produces the largest increases in CRPS and energy score. Without this module, the forecasting system loses the input-dependent corrections that adapt the generated forecasts to the current weather conditions, potentially reducing predictive accuracy at individual grid points and across complete weather fields. Removing seasonal conditioning also worsens the scores, suggesting that selecting historical forecast errors from comparable times of year and day helps construct more representative forecast ensembles. Finally, removing the historical error fields and their associated grouping procedure produces the largest increase in variogram score. This result highlights the importance of retaining the spatial structure of historical forecast errors when reproducing observed differences across grid points. Overall, the ablation results indicate that the different components contribute to distinct aspects of probabilistic weather forecast quality. For METR-LA, we compare the complete forecasting system with a control that removes the field block while retaining the same deterministic forecast prior and sampling configuration (see Table~\ref{tab:metr-operator-ablation}). In the seed-37 run, removing the field block increases CRPS, energy score, and ensemble-median MAE, indicating deterioration in both probabilistic and point forecasting performance. 

\begin{table}[!htbp]
\centering
\normalsize
\caption{Component ablation results for ERA5 weather forecasting.}
\label{tab:era5-system-ablation}

\begin{tabular*}{\textwidth}{@{\extracolsep{\fill}}lccc@{}}
\toprule
Variant & Fair CRPS $\downarrow$ & Fair Energy $\downarrow$ & Fair Variogram $\downarrow$ \\
\midrule
ATF (Full) & $\mathbf{0.084934}$ & $\mathbf{0.142665}$ & $\mathbf{0.111074}$ \\
w/o field module & $0.086483$ & $0.145756$ & $0.114338$ \\
w/o seasonal conditioning & $0.086062$ & $0.143335$ & $0.114006$ \\
w/o historical innovations & $0.086034$ & $0.143431$ & $0.115616$ \\
\bottomrule
\end{tabular*}
\end{table}
\begin{table}[!htbp]
    \centering
    \normalsize
    \caption{Component ablation results for METR-LA traffic forecasting.}
    \label{tab:metr-operator-ablation}

    \begin{tabular*}{\textwidth}{@{\extracolsep{\fill}}lccc@{}}
        \toprule
        Variant & CRPS $\downarrow$ & Energy Score $\downarrow$ & Median MAE $\downarrow$ \\
        \midrule
        ATF (Full) & \textbf{2.2163} & \textbf{3.7107} & \textbf{3.0448} \\
        w/o field module & 2.2461 & 3.7621 & 3.0678 \\
        \bottomrule
    \end{tabular*}
\end{table}

\FloatBarrier

\subsubsection{Ablation of the ATF architecture}
\label{sec:controlled-results}
In the weather forecasting system, removing the weather field module also changes the mechanism used to generate and combine forecast corrections. To assess the architecture separately, we retrain the gated ATF model (Full) and three controlled variants under matched experimental conditions. First, the additive control examine the contribution of multiplication by dropping the resulting interaction terms. Next, the static control replaces the input-dependent transformation generator with a fixed input representation to assess the role of input adaptivity. Finally, the capacity-matched conventional control removes the entire field mechanism while maintaining comparable model capacity to test its overall contribution. We then compare each control with full model using paired bootstrap intervals and adjust the primary tests for multiple comparisons. 

In the matched comparison on the 2019 ERA5 validation data, Full reduces CRPS by 0.001224 and the energy score by 0.001724 relative to conventional diffusion. The field enables the decoder to aggregate feature information through input-dependent transformations at each grid point. In contrast, the additive and static controls retain this feature mixing mechanism and do not exhibit a clear deterioration relative to the full model. These results suggest that the field architecture contributes to the forecasting performance, whereas the additional benefits of higher-order operator composition and input-dependent transformation generation are not clearly established by the current matched comparisons. Thus, the empirical evidence supports the overall field mechanism more strongly than the individual advantages of its more flexible architectural components. On the METR-LA validation data, however, the primary tests show no advantage for Full over any control. Conventional diffusion has a lower mean CRPS than Full by 0.0017.
The conventional denoiser already combines information over time and
across the road network. Because this captures some of the relationships
the field is designed to model, there may be less room for the field to
improve the traffic forecasts in this comparison.

\FloatBarrier

\section{Discussion and practical implications}
\label{sec:limitations}
In this paper, we proposed ATF, a novel diffusion-based framework for
generating several plausible forecasts from the same observations.
To capture how changes across space and time can occur together,
the framework adapts its transformations to the current input. The model represents each transformation as a matrix,
so we can identify the interactions that arise when the transformations
are composed. The approximation bound then shows how much error can result from omitting these interactions. The stability analysis addresses how the field responds to changes in its input by accounting for changes in the transformations and their weights. This bound applies to a single field evaluation with the context and diffusion step fixed. Extending it to the full sampler would require tracking changes across successive denoising steps.

To see whether this design improves forecasts, we retrain the field model and its controls under matched conditions. On ERA5, the gated field improves CRPS and the energy score relative to conventional diffusion. The additive and static controls, however, leave the separate benefits of multiplication and input dependence uncertain. For METR-LA, the matched comparison provides no clear evidence of a field benefit. These findings help interpret the benchmark results, which also reflect how the ensemble is built. For example, the weather benchmark combines the additive field with a forecast prior and ensemble postprocessing, so its gains reflect that combination. The way these forecasts are assembled matters when their values are used together. The shared shift and rescaling in Equation~\ref{eq:calibration} adjust the mean and spread at each coordinate. Recoupling, in turn, changes which values occur together in a scenario while preserving the local distributions. Such relationships matter when forecasts are averaged across regions. In the paired weather comparison, the energy score improves on the original grid and worsens after spatial averaging. A forecast used to estimate regional averages should therefore be assessed at that scale.

The intended use also matters for traffic. If a decision depends on when
or how much speeds might fall, the ensemble supplies a range of possible
trajectories. Compared with conventional diffusion, ATF improves the
reported distributional scores, consistent with a better description of
how speeds may vary. For decisions that rely on a predicted range,
however, we also need to check how often that range contains the
observations. When a single speed estimate is needed, the deterministic
prior remains more accurate than the ensemble median. The reduced weather grid, small number of training seeds, and earlier use of the assessment data limit how broadly these findings apply. To see whether they carry over to operational settings, future evaluations should use new data, measure the time it takes to generate an ensemble, and test whether the additional scenarios improve decisions such as when to issue a warning about slow traffic.

\section{Conclusions}
\label{sec:conclusion}
This study introduced the Adaptive Transformation Field (ATF), which integrates input-dependent low-rank operators into conditional diffusion models to adaptively combine information across dimensions in structured forecasting problems. By supporting additive aggregation and sequential residual composition, ATF explicitly represents individual transformations and their higher-order interactions. We established an operator-norm bound for the error incurred by truncating these interactions and a Lipschitz stability bound accounting for changes in both input features and adaptive operators under a fixed context and diffusion step. Experiments on ERA5 weather forecasting and METR-LA traffic forecasting show that the complete ATF-based systems improve selected probabilistic scores over conventional diffusion baselines. On ERA5, ATF achieves the best reported fair CRPS, energy, and variogram scores among the evaluated methods; on METR-LA, it improves fair CRPS and energy score. Matched architectural comparisons support the field module's contribution in the ERA5 setting but do not establish additional gains from higher-order composition or input adaptivity, nor a clear architectural advantage on METR-LA. These findings highlight the need to evaluate adaptive transformations within controlled forecasting pipelines and at scales relevant to downstream applications. Future work should examine ATF on independent evaluation periods with more training seeds, assess its computational trade-offs under matched budgets, and extend the stability analysis across successive reverse-diffusion steps.

\section*{Data availability}
The studies use the public ERA5/WeatherBench~2 and METR-LA
datasets cited above. Dataset access remains subject to their respective
terms. This draft does not assert a public release of the derived
checkpoints, prediction arrays, or experiment records.


\begin{thebibliography}{99}
\bibitem[Benechehab et al.(2025)]{benechehab2025adapts}
Benechehab, A., Feofanov, V., Paolo, G., Thomas, A., Filippone, M., \& Kégl, B. (2025). AdaPTS: Adapting univariate foundation models to probabilistic multivariate time series forecasting. \emph{Proceedings of the 42nd International Conference on Machine Learning}, \emph{267}, 3731--3748. \url{https://proceedings.mlr.press/v267/benechehab25a.html}

\bibitem[Castin et al.(2024)]{castin2024smooth}
Castin, V., Ablin, P., \& Peyré, G. (2024). How smooth is attention? \emph{Proceedings of the 41st International Conference on Machine Learning}, \emph{235}, 5817--5840. \url{https://proceedings.mlr.press/v235/castin24a.html}

\bibitem[Couairon et al.(2026)]{Couairon_2026}
Couairon, G., Singh, R., Charantonis, A., Lessig, C., \& Monteleoni, C. (2026). ArchesWeatherGen: Skillful and compute-efficient probabilistic weather forecasting with machine learning. \emph{Science Advances}, \emph{12}(17), eadx2372. \url{https://doi.org/10.1126/sciadv.adx2372}

\bibitem[Dao \APAand{} Gu(2024)]{dao2024duality}
Dao, T., \& Gu, A. (2024). Transformers are SSMs: Generalized models and efficient algorithms through structured state space duality. \emph{Proceedings of the 41st International Conference on Machine Learning}, \emph{235}, 10041--10071. \url{https://proceedings.mlr.press/v235/dao24a.html}

\bibitem[Flos et al.(2026)]{Flos_2026}
Flos, M., François, B., Schicker, I., Whan, K., \& Perrone, E. (2026). COBASE: A new copula-based shuffling method for ensemble weather forecast postprocessing. \emph{Quarterly Journal of the Royal Meteorological Society}, \emph{152}(777), e70138. \url{https://doi.org/10.1002/qj.70138}

\bibitem[Gneiting \APAand{} Katzfuss(2014)]{gneiting2014probabilistic}
Gneiting, T., \& Katzfuss, M. (2014). Probabilistic forecasting. \emph{Annual Review of Statistics and Its Application}, \emph{1}(1), 125--151. \url{https://doi.org/10.1146/annurev-statistics-062713-085831}

\bibitem[Jia et al.(2016)]{debrabandere2016dynamic}
Jia, X., De Brabandere, B., Tuytelaars, T., \& Van Gool, L. (2016). Dynamic filter networks. \emph{Advances in Neural Information Processing Systems}, \emph{29}, 667--675.

\bibitem[Kollovieh et al.(2025)]{kollovieh2025flow}
Kollovieh, M., Lienen, M., Lüdke, D., Schwinn, L., \& Günnemann, S. (2025). Flow matching with gaussian process priors for probabilistic time series forecasting. \emph{The Thirteenth International Conference on Learning Representations}. \url{https://openreview.net/forum?id=uxVBbSlKQ4}

\bibitem[Lakatos(2026)]{Lakatos_2026}
Lakatos, M. (2026). A composite-loss graph neural network for the multivariate post-processing of ensemble weather forecasts. \emph{Quarterly Journal of the Royal Meteorological Society}, \emph{152}(777), e70119. \url{https://doi.org/10.1002/qj.70119}

\bibitem[Li et al.(2018)]{li2018dcrnn}
Li, Y., Yu, R., Shahabi, C., \& Liu, Y. (2018). Diffusion convolutional recurrent neural network: Data-driven traffic forecasting. \emph{International Conference on Learning Representations}.

\bibitem[L. Lin et al.(2025)]{lin2025iclrw-specstg}
Lin, L., Shi, D., Han, A., \& Gao, J. (2025). SpecSTG: A Fast Spectral Diffusion Framework for Probabilistic Spatio-Temporal Traffic Forecasting. \emph{ICLR 2025 Workshops: DeLTa}. \url{https://openreview.net/forum?id=GZpNzgf0ic}

\bibitem[S. Lin et al.(2025)]{lin2025temporalquery}
Lin, S., Chen, H., Wu, H., Qiu, C., \& Lin, W. (2025). Temporal query network for efficient multivariate time series forecasting. \emph{Proceedings of the 42nd International Conference on Machine Learning}, \emph{267}, 37797--37814. \url{https://proceedings.mlr.press/v267/lin25e.html}

\bibitem[H. Liu et al.(2023)]{Liu_2023}
Liu, H., Dong, Z., Jiang, R., Deng, J., Deng, J., Chen, Q., \& Song, X. (2023). Spatio-temporal adaptive embedding makes vanilla transformer sota for traffic forecasting. \emph{Proceedings of the 32nd ACM International Conference on Information and Knowledge Management}, 4125--4129. \url{https://doi.org/10.1145/3583780.3615160}

\bibitem[J. Liu et al.(2024)]{liu2024retrieval}
Liu, J., Yang, L., Li, H., \& Hong, S. (2024). Retrieval-augmented diffusion models for time series forecasting. \emph{Advances in Neural Information Processing Systems}, \emph{37}, 2766--2786. \url{https://doi.org/10.52202/079017-0091}

\bibitem[Y. Liu et al.(2024)]{liu2024itransformer}
Liu, Y., Hu, T., Zhang, H., Wu, H., Wang, S., Ma, L., \& Long, M. (2024). Itransformer: Inverted transformers are effective for time series forecasting. \emph{International Conference on Learning Representations}. \url{https://openreview.net/forum?id=JePfAI8fah}

\bibitem[Mardani et al.(2025)]{Mardani_2025}
Mardani, M., Brenowitz, N., Cohen, Y., Pathak, J., Chen, C.-Y., Liu, C.-C., Vahdat, A., Nabian, M. A., Ge, T., Subramaniam, A., Kashinath, K., Kautz, J., \& Pritchard, M. (2025). Residual corrective diffusion modeling for km-scale atmospheric downscaling. \emph{Communications Earth \& Environment}, \emph{6}(1), 124. \url{https://doi.org/10.1038/s43247-025-02042-5}

\bibitem[Mockert et al.(2024)]{Mockert_2024}
Mockert, F., Grams, C. M., Lerch, S., Osman, M., \& Quinting, J. (2024). Multivariate post-processing of probabilistic sub-seasonal weather regime forecasts. \emph{Quarterly Journal of the Royal Meteorological Society}, \emph{150}(765), 4771--4787. \url{https://doi.org/10.1002/qj.4840}

\bibitem[Möller et al.(2013)]{moller2013multivariate}
Möller, A., Lenkoski, A., \& Thorarinsdottir, T. L. (2013). Multivariate probabilistic forecasting using ensemble bayesian model averaging and copulas. \emph{Quarterly Journal of the Royal Meteorological Society}, \emph{139}(673), 982--991. \url{https://doi.org/10.1002/qj.2009}

\bibitem[Price et al.(2025)]{price2025gencast}
Price, I., Sanchez-Gonzalez, A., Alet, F., Andersson, T. R., El-Kadi, A., Masters, D., Ewalds, T., Stott, J., Mohamed, S., Battaglia, P., Lam, R., \& Willson, M. (2025). Probabilistic weather forecasting with machine learning. \emph{Nature}, \emph{637}, 84--90. \url{https://doi.org/10.1038/s41586-024-08252-9}

\bibitem[Rangapuram et al.(2018)]{NEURIPS2018_5cf68969}
Rangapuram, S. S., Seeger, M. W., Gasthaus, J., Stella, L., Wang, Y., \& Januschowski, T. (2018). Deep state space models for time series forecasting. In S. Bengio, H. Wallach, H. Larochelle, K. Grauman, N. Cesa-Bianchi, \& R. Garnett (Eds.), \emph{Advances in neural information processing systems} (Vol. 31). Curran Associates, Inc. \url{https://proceedings.neurips.cc/paper_files/paper/2018/file/5cf68969fb67aa6082363a6d4e6468e2-Paper.pdf}

\bibitem[Rasp et al.(2024)]{rasp2024weatherbench2}
Rasp, S., Hoyer, S., Merose, A., Langmore, I., Battaglia, P., Russell, T., Sanchez-Gonzalez, A., Yang, V., Carver, R., Agrawal, S., Chantry, M., Ben Bouallegue, Z., Dueben, P., Bromberg, C., Sisk, J., Barrington, L., Bell, A., \& Sha, F. (2024). WeatherBench 2: A benchmark for the next generation of data-driven global weather models. \emph{Journal of Advances in Modeling Earth Systems}, \emph{16}(6), e2023MS004019. \url{https://doi.org/10.1029/2023MS004019}

\bibitem[Salinas et al.(2019)]{NEURIPS2019_0b105cf1}
Salinas, D., Bohlke-Schneider, M., Callot, L., Medico, R., \& Gasthaus, J. (2019). High-dimensional multivariate forecasting with low-rank Gaussian copula processes. In H. Wallach, H. Larochelle, A. Beygelzimer, F. d\textquoteright{}Alché-Buc, E. Fox, \& R. Garnett (Eds.), \emph{Advances in neural information processing systems} (Vol. 32). Curran Associates, Inc. \url{https://proceedings.neurips.cc/paper_files/paper/2019/file/0b105cf1504c4e241fcc6d519ea962fb-Paper.pdf}

\bibitem[Schefzik et al.(2013)]{schefzik2013ensemble}
Schefzik, R., Thorarinsdottir, T. L., \& Gneiting, T. (2013). Uncertainty quantification in complex simulation models using ensemble copula coupling. \emph{Statistical Science}, \emph{28}(4), 616--640. \url{https://doi.org/10.1214/13-STS443}

\bibitem[Scheuerer \APAand{} Hamill(2015)]{scheuerer2015variogram}
Scheuerer, M., \& Hamill, T. M. (2015). Variogram-based proper scoring rules for probabilistic forecasts of multivariate quantities. \emph{Monthly Weather Review}, \emph{143}(4), 1321--1334. \url{https://doi.org/10.1175/MWR-D-14-00269.1}

\bibitem[Shen \APAand{} Kwok(2023)]{shen2023icml}
Shen, L., \& Kwok, J. (2023). Non-autoregressive conditional diffusion models for time series prediction. \emph{Proceedings of the 40th International Conference on Machine Learning}, \emph{202}, 31016--31029. \url{https://proceedings.mlr.press/v202/shen23d.html}

\bibitem[Siffat et al.(2026)]{Siffat_2026}
Siffat, S. A., Wang, Q. J., Whan, K., \& Weyer, E. (2026). Convolutional neural network postprocessing to generate spatially correlated ensemble precipitation forecasts. \emph{Monthly Weather Review}, \emph{154}(8), 1787--1802. \url{https://doi.org/10.1175/MWR-D-25-0219.1}

\bibitem[Trotta(2024)]{Trotta_2024}
Trotta, B. (2024). Neighborhood ensemble copula coupling: Smoother and sharper calibrated ensembles. \emph{Journal of Hydrometeorology}, \emph{25}(8), 1209--1219. \url{https://doi.org/10.1175/jhm-d-23-0188.1}

\bibitem[Wang et al.(2024)]{ICLR2024_a7ac8a21}
Wang, S., Wu, H., Shi, X., Hu, T., Luo, H., Ma, L., Zhang, J. Y., \& Zhou, J. (2024). TimeMixer: Decomposable multiscale mixing for time series forecasting. In B. Kim, Y. Yue, S. Chaudhuri, K. Fragkiadaki, M. Khan, \& Y. Sun (Eds.), \emph{International conference on learning representations} (pp. 38626--38652, Vol. 2024). \url{https://proceedings.iclr.cc/paper_files/paper/2024/file/a7ac8a21e5a27e7ab31a5f42a0117bdb-Paper-Conference.pdf}

\bibitem[Wen et al.(2023)]{wen2023diffstg}
Wen, H., Lin, Y., Xia, Y., Wan, H., Wen, Q., Zimmermann, R., \& Liang, Y. (2023). DiffSTG: Probabilistic spatio-temporal graph forecasting with denoising diffusion models. \emph{Proceedings of the 31st ACM International Conference on Advances in Geographic Information Systems}, 1--12. \url{https://doi.org/10.1145/3589132.3625614}

\bibitem[Wu et al.(2019)]{wu2019graphwavenet}
Wu, Z., Pan, S., Long, G., Jiang, J., \& Zhang, C. (2019). Graph wavenet for deep spatial-temporal graph modeling. \emph{Proceedings of the Twenty-Eighth International Joint Conference on Artificial Intelligence}, 1907--1913. \url{https://doi.org/10.24963/ijcai.2019/264}

\bibitem[Zheng \APAand{} Sun(2024)]{zheng2024correlated}
Zheng, V. Z., \& Sun, L. (2024). Multivariate probabilistic time series forecasting with correlated errors. \emph{Advances in Neural Information Processing Systems}, \emph{37}, 54288--54329. \url{https://doi.org/10.52202/079017-1720}

\end{thebibliography}
\end{document}


\spacingset{1.5}
\maketitle
\raggedbottom
\appendix
\noindent This material contains extended derivations, qualitative examples,
and the complete retained analysis of the independent retraining studies.
Main-text references identify the corresponding companion-article
definition or comparison by name. The appendix tables distinguish
complete-system benchmarks from independently retrained architecture studies.
\section{Extended derivations}
\label{app:proofs}

\subsection{Residual products and ordered terms}
Let $\mathbf T_k$ be the fixed operator for transformation $k$ and
$a_k=\opnorm{\mathbf T_k}$. Choosing either $\mathbf T_k$ or the identity
from each residual factor gives
\begin{equation}
 \prod_{k=K}^1(\mathbf I+\mathbf T_k)
 =\mathbf I+\sum_{\varnothing\ne S\subseteq\{1,\ldots,K\}}
       \mathbf T_{k_{|S|}}\cdots\mathbf T_{k_1},
 \qquad k_1<\cdots<k_{|S|}.
 \label{sup:expansion}
\end{equation}
Multiplying the $K-1$ factor expansion on the left by
$(\mathbf I+\mathbf T_K)$ leaves every old subset and adds every
subset containing $K$, each exactly once. Deleting terms of order two and
higher gives the first-order control. The triangle inequality bounds its
operator-norm error by
$\sum_{|S|\ge2}\prod_{k\in S}a_k=
\prod_k(1+a_k)-1-\sum_k a_k$.
With interaction weights $g_S$, the corresponding bound is
$\sum_{|S|\ge2}|g_S|\prod_{k\in S}a_k$.

For fixed operators acting on different tensor axes, the defining index contractions commute because they sum over different indices. For operators on
the same axis, reversing two residual factors changes their product by
$\mathbf T_{k'}\mathbf T_k-\mathbf T_k\mathbf T_{k'}$.
Higher-order terms can therefore be present without order sensitivity.
These statements hold with factors fixed inside the block; they do not
describe a scheme that regenerates a factor after every intermediate update.

\subsection{Adaptive stability: complete telescoping argument}
Assume the uniform bounds and Lipschitz conditions stated in the main
article. For an ordered subset $S=\{k_1<\cdots<k_q\}$, insert one factor
from $\mathbf h$ at a time into the product at $\mathbf h'$. Let $\nu$ denote a position in the ordered product, so $k_\nu$ is the index of the transformation at that position. This gives
\begin{align}
 &\mathbf T_S(\mathbf h)-\mathbf T_S(\mathbf h')\notag\\
 &=\sum_{\nu=1}^{q}
 \left[\prod_{\nu'=q}^{\nu+1}\mathbf T_{k_{\nu'}}(\mathbf h)\right]
 [\mathbf T_{k_\nu}(\mathbf h)-\mathbf T_{k_\nu}(\mathbf h')]
 \left[\prod_{\nu'=\nu-1}^{1}\mathbf T_{k_{\nu'}}(\mathbf h')\right].
 \label{sup:telescoping}
\end{align}
An empty product is the identity. Submultiplicativity implies
\begin{equation}
 \opnorm{\mathbf T_S(\mathbf h)-\mathbf T_S(\mathbf h')}
 \le\left(\sum_{k\in S}L_k
       \prod_{k'\in S\setminus\{k\}}a_{k'}\right)
       \vnorm{\mathbf h-\mathbf h'}.
\end{equation}
For the weighted product $\omega_S(\mathbf h)\mathbf T_S(\mathbf h)$,
bounding the change in the coefficient and the change in the product
separately gives the following upper bound on its Lipschitz constant:
$L_S^{\mathrm{coef}}\prod_{k\in S}a_k+
b_S\sum_{k\in S}L_k\prod_{k'\in S\setminus\{k\}}a_{k'}$.
Summing proves the stated constant $D_{\mathrm{stab}}$, while direct submultiplicativity
gives $\opnorm{\mathbf G(\mathbf h)}\le C_{\mathrm{stab}}$. Finally,
\begin{align}
 \Phi(\mathbf h)-\Phi(\mathbf h')
 &=\mathbf G(\mathbf h)(\mathbf h-\mathbf h')
   +[\mathbf G(\mathbf h)-\mathbf G(\mathbf h')]\mathbf h',\\
 \vnorm{\Phi(\mathbf h)-\Phi(\mathbf h')}
 &\le (C_{\mathrm{stab}}+R D_{\mathrm{stab}})\vnorm{\mathbf h-\mathbf h'}.
\end{align}
The constants must bound both inputs over the stated domain. A bounded
amplitude parameterization alone does not establish the Lipschitz
conditions of the generator. Moreover, this bound holds at fixed context
and diffusion step, and is not a convergence theorem for training or a contraction
theorem for all reverse-sampling steps.

\subsection{Noise lifting in matrix coordinates}
Consider two decoder transformations at diffusion step $t$. Both act on the
same $d_{\mathrm{ch}}$ feature channels. For transformation $k$, write its noisy
matrix as $\mathbf A^{\mathrm{coord}}_{k,t}=\mathbf B^{\mathrm{coord}}_{k,t}+\sigma_t\boldsymbol{\Xi}_k$.
Here $\mathbf B^{\mathrm{coord}}_{k,t}$ is the conditional center plus the
scaled clean residual, and $\boldsymbol{\Xi}_k$ is the corresponding matrix
of Gaussian noise. For sequential composition, direct multiplication gives
\begin{align}
 &(\mathbf I+\mathbf A^{\mathrm{coord}}_{2,t})(\mathbf I+\mathbf A^{\mathrm{coord}}_{1,t})\notag\\
 &=(\mathbf I+\mathbf B^{\mathrm{coord}}_{2,t})(\mathbf I+\mathbf B^{\mathrm{coord}}_{1,t})
 +\sigma_t[\boldsymbol{\Xi}_2(\mathbf I+\mathbf B^{\mathrm{coord}}_{1,t})+(\mathbf I+\mathbf B^{\mathrm{coord}}_{2,t})\boldsymbol{\Xi}_1]
 +\sigma_t^2\boldsymbol{\Xi}_2\boldsymbol{\Xi}_1.
\end{align}
The last term is a product of noisy coordinates. The expression explains
how Gaussian noise in the base coordinates can produce non-Gaussian
variation after decoding. It does not define a new forward noise process,
and does not require independent factors for the algebraic identity.

\subsection{Calibration of ensemble values}
At a given forecast coordinate, write
$x_s'=\bar x+\delta+e^\lambda(x_s-\bar x)$.
The mean is $\bar x+\delta$, and for the sample variance with denominator
$M_{\mathrm{ens}}-1$,
\begin{equation}
 \frac{1}{M_{\mathrm{ens}}-1}\sum_s(x_s'-\bar x')^2
 =e^{2\lambda}\frac{1}{M_{\mathrm{ens}}-1}\sum_s(x_s-\bar x)^2.
\end{equation}
For every pair of members,
$x_s'-x_r'=e^\lambda(x_s-x_r)$, so ordering and ties are preserved.
The shared fields may themselves depend on ensemble summaries; the
identity still holds for each realized ensemble because the same fields
are applied to every member at that coordinate. Interval coverage therefore needs a separate comparison with observed outcomes.

\subsection{A counterexample for marginal and joint agreement}
Consider two equal-weight two-member ensembles in two dimensions:
$\{(-1,-1),(1,1)\}$ and $\{(-1,1),\allowbreak(1,-1)\}$. Every coordinate has the
same empirical marginal in the two ensembles. Their pointwise CRPS and
coordinate-wise quantile coverages are therefore identical for any target.
For the target vector $\mathbf y=(1,1)$ and ensemble vectors $\mathbf x_s$, the empirical Energy score with Euclidean distance \citep{Gneiting_2007}
$M_{\mathrm{ens}}^{-1}\sum_s\|\mathbf x_s-\mathbf y\|_2-
(2M_{\mathrm{ens}}^2)^{-1}\sum_{s,r}\|\mathbf x_s-\mathbf x_r\|_2$ is $\sqrt2/2$ for the first
ensemble and $2-\sqrt2/2$ for the second. The example uses the empirical
distribution score, not the fair off-diagonal estimator, and serves only
to demonstrate that unchanged marginals need not imply an unchanged
joint score. Aggregating by the sum also changes the ensemble from
$\{-2,2\}$ to $\{0,0\}$.

\subsection{Finite-ensemble score conventions}
At forecast coordinate $j$, the fair CRPS for $M_{\mathrm{ens}}>1$ members is
\begin{equation}
 \mathrm{CRPS}_{\mathrm{fair}}(j)
 =\frac{1}{M_{\mathrm{ens}}}\sum_{s=1}^{M_{\mathrm{ens}}}|x_{s,j}-y_j|
  -\frac{1}{2M_{\mathrm{ens}}(M_{\mathrm{ens}}-1)}\sum_{s\ne r}|x_{s,j}-x_{r,j}|.
\end{equation}
The sum over $s\ne r$ includes all ordered pairs of distinct members.
For the fair Energy score used in the benchmarks, the absolute differences
are replaced by the distance $d_{\mathrm{RMS}}$ between complete forecasts
or between a forecast and the observed outcome. The finite-ensemble unbiasedness
interpretation assumes independent identically distributed members from
the forecast distribution. The same formulas give finite-ensemble scores for dependent or stratified members, but the usual unbiasedness claim does not follow. Each dataset retains its original variable normalization and target-space distances.

\section{Visual Comparisons}
\label{app:visual-comparisons}

We show ground truth (GT) alongside predictions from the Adaptive Transformation Field (ATF).
These examples illustrate spatial structure and ensemble behavior;
the quantitative comparisons remain in the main tables.

\subsection{ERA5: spatial forecasts}

The weather figures use the final benchmark checkpoint and its frozen
seasonal ensemble rules. The original forecast origin is retained: its
observed context has the largest 99th-percentile pressure gradient over
$30$--$70^\circ$N among the archived 2022 cases. The geographic view is
located from the minimum pressure in that context. Neither choice uses
future observations, predictions, or errors.

\begin{figure}[!htbp]
  \centering
  \includegraphics[width=\linewidth]{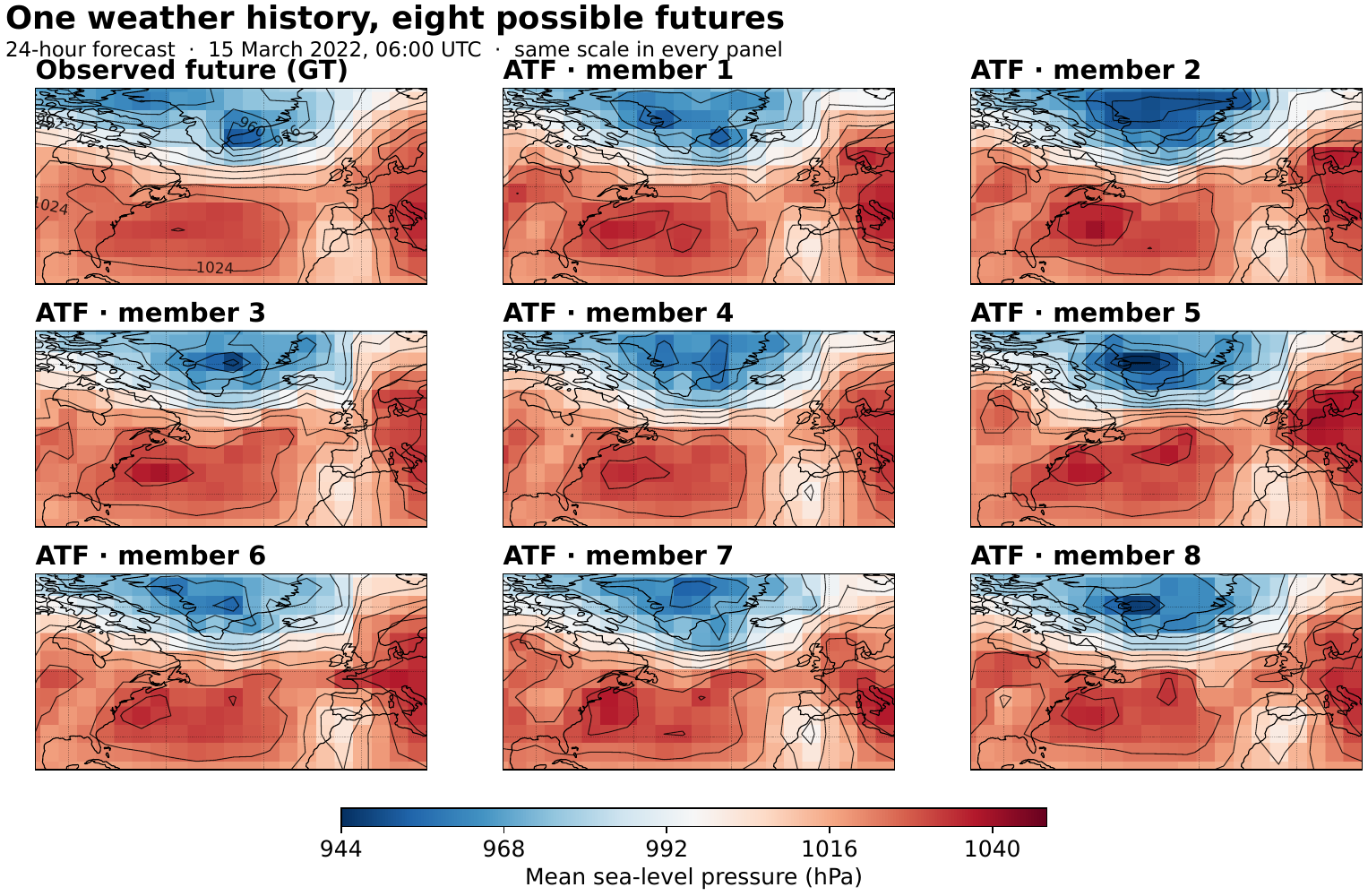}
  \caption{The ERA5 reference and all eight ATF members at the same
  forecast time. Colors and contours show mean sea-level pressure on a
  common scale. The North Atlantic view is selected from observed context;
  native-grid values are not smoothed.}
  \label{fig:era5-fields}
\end{figure}

Figure~\ref{fig:era5-fields} shows all eight members for mean sea-level
pressure at a 24-hour lead. This is a new fixed-seed, visualization-only
realization of the final system, not a replay of the original full-test
random-number sequence. Inference runs on the CPU. Checkpoint
normalization, validation bias, ensemble weights, and historical sampling
rules remain frozen, and the benchmark scores are not recomputed.

\FloatBarrier

\begin{figure}[!htbp]
  \centering
  \includegraphics[width=\linewidth]{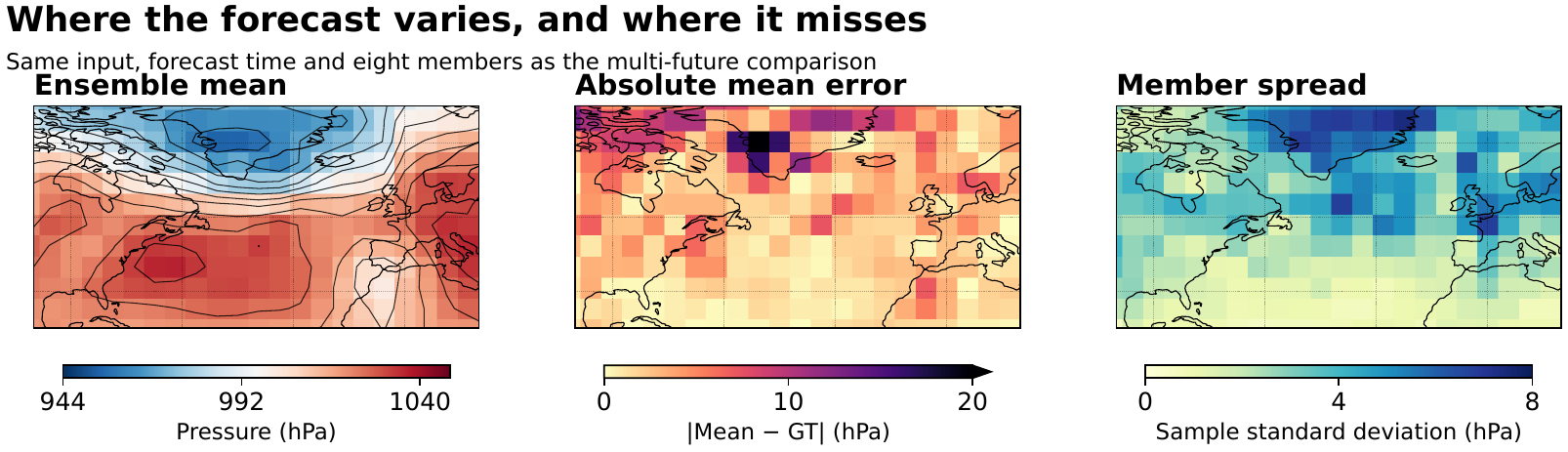}
  \caption{Mean forecast, absolute error of the ensemble mean, and member spread for the
  same eight forecasts. Spread is the sample standard deviation, not an
  interval with a stated coverage probability. Each panel has its own
  labeled physical scale; the error color bar extends above 20 hPa.}
  \label{fig:era5-error-spread}
\end{figure}

Figure~\ref{fig:era5-error-spread} separates three quantities: the mean
forecast, its error against the reference, and variation among members.
The forecast captures the broad pressure contrast, but substantial errors
remain near Greenland. The spread is also larger in the north, although
its spatial pattern does not reproduce the error map. Thus, dispersion is
information about disagreement among forecasts, not the realized forecast error or
a calibrated confidence interval. This single case illustrates that
distinction; full-assessment scores and coverage provide the quality checks.

\FloatBarrier

\subsection{METR-LA: traffic forecasts}

\begin{figure}[!htbp]
  \centering
  \includegraphics[width=\linewidth]{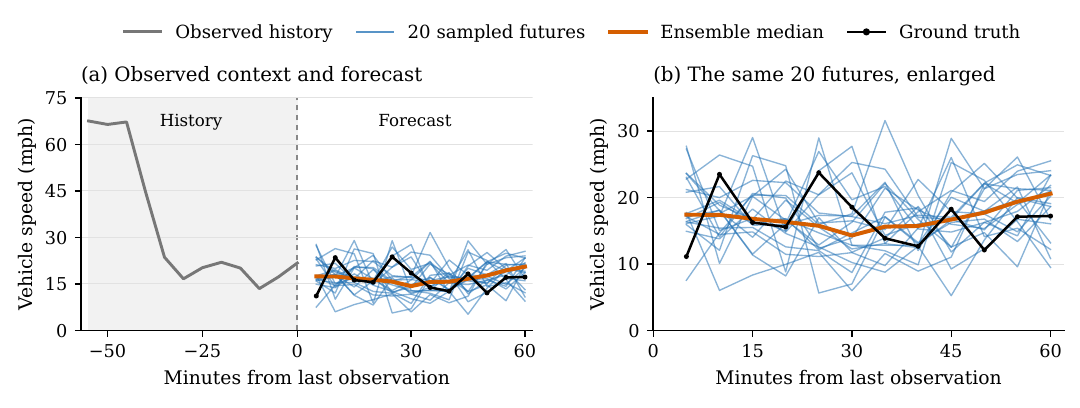}
  \caption{Multiple futures for the same traffic history. (a) History and
  all twenty ATF forecasts. (b) The same future interval with an enlarged
  vertical scale. Gray shows history, blue individual forecasts, orange
  their pointwise median, and black the observed future. This one example
  illustrates sample variation and errors, not network-wide accuracy.}
  \label{supp-fig:metr-forecasts}
\end{figure}

Figure~\ref{supp-fig:metr-forecasts} shows all twenty stored members from the
frozen benchmark checkpoint at sensor 163. This sensor has the highest
observed training-period speed variability. The fixed forecast origin is
case 45; selection did not use future observations or prediction errors.
The samples were exported locally for visualization, separately from the
stored aggregate benchmark scores. No members are smoothed or omitted.

\FloatBarrier

\section{Detailed Ablation Protocols}
\label{app:details}
\label{app:ablation-protocols}

\subsection{Benchmark-system ablation details}
\label{app:benchmark-system-ablation}

\paragraph{ERA5 controls and selection.}
The main-text comparison reuses the three archived checkpoints of the
additive ERA5 benchmark system
(seeds 37, 73, and 101), 1,457 assessment origins in 2022, eight-member
ensembles, and the same metric implementations. Recomputed Full scores
match the archived per-case results within $5\times10^{-6}$.
The operator-free control uses the pretrained CNN shared by those
checkpoints, removes operator-specific prior transformations, innovations,
and dependence ranks, and rebuilds the historical residual library around
the CNN forecast. It is one shared CNN, not three independently trained
CNNs. Removing seasonal conditioning eliminates both day-of-year and
UTC-hour matching; removing historical innovations retains the forecast
center and operator innovations.

Each control minimizes validation fair CRPS over spread scales
$\{0.5,0.75,0.875,1,1.125,1.25,1.5\}$. Selection uses blocked 2018 and
2019 folds, with 256 scoring origins per fold and a gap longer than the
input-plus-target window. Residual libraries and bias corrections use the
opposite fold. The original pointwise operator scale stays frozen, so
nuisance estimation is not fully out-of-fold. All scales are frozen before
loading 2022, although that year had been examined previously. Variogram
uses the corresponding Full residual normalizer for every variant.
These are fixed-system removals with validation recalibration, not
parameter-matched architecture retraining.

Removing seasonal conditioning increases mean CRPS, Energy, and Variogram
by 1.33\%, 0.47\%, and 2.64\%; removing historical innovations increases
them by 1.29\%, 0.54\%, and 4.09\%. The operator-module removal increases
Variogram by 2.94\%. Removing both innovation sources yields a deterministic
reference, increasing mean CRPS and Energy by 41.10\% and 42.01\%.
Independently permuting member identities at each coordinate leaves CRPS
and coverage unchanged, worsens Variogram, and slightly improves the
single-scale Energy score. These additional diagnostics are distinct from
the probabilistic-model removals in the main-text ERA5 system ablation.

\paragraph{METR-LA single-run source and multi-seed analysis.}
The main-text METR-LA ablation reports the original seed-37 test
results for Full and its conventional residual-diffusion control, using
20 members and 50 sampling steps with the same seed-specific STAEformer
prior. Full is unchanged from the main table. These point estimates are
not averages over seeds. The original test set had been exposed during
earlier development, so this is a retrospective comparison.

The archived extension additionally evaluates seeds 73 and 101. In the paired
circular-block bootstrap, control-minus-Full differences are $0.0185$
(95\% CI $[-0.0012,\,0.0343]$) for CRPS, $0.0243$
($[-0.0137,\,0.0517]$) for Energy, and $-0.0083$
($[-0.0576,\,0.0232]$) for median MAE. All intervals include zero.
The probabilistic ordering reverses for seed 101, while the median-MAE
ordering reverses for seed 73. This fixed-test analysis is separate from
the independently retrained validation-only architecture study below.

\paragraph{Scope of the independent retraining protocols.}
The following protocols concern the independently retrained studies in
Appendix~\ref{app:retrained-architecture}. Completed ERA5 and METR-LA
results are reported separately. Configurations,
checkpoint hashes, and code revisions distinguish these studies from the
benchmark-system ablations above.

\subsection{ERA5: selection on 2018, assessment on 2019}

The study retains the historical training interval, selects checkpoints and
a single ensemble scale on 2018, and assesses the frozen choices on all
1,457 six-hourly origins in 2019. The deterministic backbone is trained and
selected before component retraining and then frozen. The three structured
arms each have 3,741,859 trainable parameters; the conventional control has
3,741,904. The models use eight ensemble members and share the selection
and assessment procedure.

Bootstrap replicates resample training seed and then 28-day circular blocks
of 112 six-hourly origins. CRPS and Energy define six primary hypotheses
across the three Full-versus-control comparisons, with one Holm correction.
Variogram and coverage diagnostics are secondary. Since 2019 had appeared
in earlier validation analyses, this is a preregistered locked re-analysis,
not a never-seen confirmatory test.

\subsection{METR-LA: embargoed validation-only assessment}

The original test had already been exposed during earlier development.
The controlled study therefore selects on validation batches $[0,50)$,
embargoes batch 50 (16 forecast origins), and assesses on batches
$[51,\mathrm{end})$. The embargo prevents overlap between the 12-step
targets on the selection and assessment sides. A common STAEformer prior
is selected under the selection protocol and frozen across all four arms.
Full and the matched conventional model have 1,178,800 and 1,178,995
trainable parameters, respectively. All four retrained traffic models
use $\alpha_t\boldsymbol{\epsilon}-\sigma_t\mathbf z_0$ as the training
target. The traffic benchmark uses the added noise $\boldsymbol{\epsilon}$.

Confidence intervals resample training seeds and then 24-hour circular
blocks of 288 stride-one origins. The six primary Full-better hypotheses
cover CRPS and Energy against the three controls. This validation-only
assessment is not pooled with the original-test benchmark or its older
bootstrap results. Those analyses use different models, assessment units,
and exposure histories.

\subsection{Independently retrained architecture studies}
\label{app:retrained-architecture}

\paragraph{Questions and model variants.}
We test three properties separately: higher-order composition, sample
adaptivity, and the structured field itself. The Full model uses
$\Phi_{\theta,t}(\mathbf h_t)$, written as $\Phi(\mathbf h)$ in the main
text when the parameters and diffusion step are understood. The
\emph{w/o higher-order interactions} control deletes only its higher-order
sum:
\begin{equation}
    \Phi^{\mathrm{add}}_{\theta,t}(\mathbf{h}_t)
      =\left(\mathbf I+\sum_k w_k\mathbf T_k\right)\mathbf{h}_t.
    \label{eq:additive-controls}
\end{equation}
The superscript $\mathrm{add}$ identifies this control, not another name for
Full. Both arms use the same gate parameterization for the first-order
terms, so the control retains active trainable parameters rather than unused
placeholders. Its parameter count, factor generators, and latent budget
match Full. Appendix~\ref{app:truncation} gives the unit-coefficient
truncation bound.

The \emph{w/o sample adaptivity} arm replaces sample-dependent descriptors
by a sample-invariant descriptor, retaining time conditioning where the
generator uses it. The \emph{w/o ATF} arm replaces the structured
module by a capacity-matched conventional denoiser. These are distinct
interventions: the additive arm is not the conventional-diffusion baseline.
All arms are retrained independently rather than obtained by disabling
modules only at inference. 

\paragraph{Retraining and statistical protocol.}
The completed ERA5 and METR-LA studies use seeds 37, 73, and 101, with common
partitions, deterministic-backbone protocols, optimization and sampling
budgets, checkpoint-selection rules, minibatch order, and evaluation noise
within each study. Models with the same topology share initialization. With zero initial interaction gates, the matched Full and additive fields coincide at initialization. Checkpoints are selected independently by the same
selection objective and deterministic tie breaker. Assessment scores are
not used to select a checkpoint. Exact partitions, parameter counts, and
exposure histories are given in Appendix~\ref{app:ablation-protocols}.

Let $\mathrm{Score}_{a,\rho,n}$ be the score for control $a$ at forecast
origin $n$ in the run with training seed $\rho$. For scores where lower
is better, the paired difference is
\begin{equation}
  \Delta^{\mathrm{score}}_a = \frac{1}{N_{\mathrm{seed}}}\sum_{\rho}
  \left[\frac{1}{|U_\rho|}\sum_{n\in U_\rho}
  \bigl(\mathrm{Score}_{a,\rho,n}-\mathrm{Score}_{\mathrm{full},\rho,n}\bigr)\right].
  \label{eq:ablation-effect}
\end{equation}
The sum over $\rho$ includes all $N_{\mathrm{seed}}$ training seeds
(37, 73, and 101), and $U_\rho$ contains the forecast origins assessed
for that seed. A positive $\Delta^{\mathrm{score}}_a$ favors Full. We use
20,000 hierarchical paired bootstrap replicates, resampling training seeds
and then temporal blocks, with 95\% percentile intervals. One-sided,
null-centered tests assess the prespecified Full-better direction, and Holm
correction covers the six primary comparisons within each completed dataset
study. Point error, coverage, diversity, and other secondary diagnostics are
not used to rescue a failed primary test. A nonsignificant result does not
establish equivalence.

\paragraph{ERA5: a field benefit without an isolated product benefit.}
Table~\ref{tab:era5-core-ablation} reports the locked 2019 re-analysis. Full
improves CRPS and Energy over the matched conventional model, with
control-minus-Full differences of $0.001224$ and $0.001724$; both one-sided
Holm-adjusted $p$-values are $0.0003$. However, the intervals for Full versus
the additive and static controls include zero. The analysis supports the
structured field relative to this conventional control, not a separate
advantage from multiplication or sample adaptivity.

\begin{table}[!htbp]
\centering
\small
\caption{ERA5 core ablation on the previously exposed 2019 validation year.
Values are mean $\pm$ sample standard deviation across three training seeds.
Bold marks the lowest mean, not statistical significance. The paired tests
use 28-day blocks and differ from the retrospective 2022 benchmark.}
\label{tab:era5-core-ablation}
\begin{tabular}{@{}lcc@{}}
\toprule
Ablation variant & Fair CRPS $\downarrow$ & Fair Energy $\downarrow$ \\
\midrule
ATF (Full) & $0.087514\pm0.000019$ & $0.145874\pm0.000038$ \\
w/o higher-order interactions & $0.087509\pm0.000017$ & $0.145870\pm0.000045$ \\
w/o sample adaptivity & $\mathbf{0.087494\pm0.000129}$ & $\mathbf{0.145839\pm0.000143}$ \\
w/o ATF & $0.088738\pm0.000045$ & $0.147598\pm0.000220$ \\
\bottomrule
\end{tabular}
\end{table}

\paragraph{METR-LA: no demonstrated Full-model advantage.}
Table~\ref{tab:metr-core-ablation} reports the separate validation-only
study. Full does not pass the prespecified superiority rule against any
control. Its differences from the additive and static arms are small and
their confidence intervals include zero. The conventional control has lower
fair CRPS, with control-minus-Full $-0.0017$ and a 95\% interval
$[-0.0032,-0.0001]$; its Energy interval includes zero. The reported adjusted
tests concern Full-model superiority, not the opposite-direction hypothesis.
These results do not attribute the original-test system gain to
multiplicative composition.

\begin{table}[!htbp]
\centering
\small
\caption{METR-LA validation-only core ablation. All rows are independently
retrained. $\Delta^{\mathrm{score}}_a$ is control minus Full; positive values favor Full.
Intervals use a 20,000-replicate hierarchical paired circular-block
bootstrap with 24-hour blocks. One-sided tests of Full-model superiority are
Holm-corrected across all six primary hypotheses. Bold marks the best mean
within each metric panel.}
\label{tab:metr-core-ablation}
\setlength{\tabcolsep}{4pt}
\renewcommand{\arraystretch}{1.1}
\begin{tabular}{@{}lrrr@{}}
\toprule
\multicolumn{4}{@{}l}{\textbf{Fair CRPS $\downarrow$}} \\
Ablation variant & Mean $\pm$ SD & $\Delta^{\mathrm{score}}_a$ [95\% CI] & Holm $p$ \\
\midrule
ATF (Full) & $1.82630 \pm 0.00095$ & -- & -- \\
w/o higher-order interactions & $1.82604 \pm 0.00024$ & $-0.0003\;[-0.0013,+0.0007]$ & 1.000 \\
w/o sample adaptivity & $1.82591 \pm 0.00074$ & $-0.0004\;[-0.0019,+0.0012]$ & 1.000 \\
w/o ATF & $\mathbf{1.82461 \pm 0.00055}$ & $-0.0017\;[-0.0032,-0.0001]$ & 1.000 \\
\midrule
\multicolumn{4}{@{}l}{\textbf{Fair Energy $\downarrow$}} \\
Ablation variant & Mean $\pm$ SD & $\Delta^{\mathrm{score}}_a$ [95\% CI] & Holm $p$ \\
\midrule
ATF (Full) & $3.27413 \pm 0.00132$ & -- & -- \\
w/o higher-order interactions & $3.27500 \pm 0.00061$ & $+0.0009\;[-0.0008,+0.0029]$ & 1.000 \\
w/o sample adaptivity & $\mathbf{3.27308 \pm 0.00164}$ & $-0.0010\;[-0.0024,+0.0002]$ & 1.000 \\
w/o ATF & $3.27309 \pm 0.00152$ & $-0.0010\;[-0.0025,+0.0005]$ & 1.000 \\
\bottomrule
\end{tabular}
\end{table}

\section{First-Order Interpretation of the Ablation}
\label{app:truncation}

When $w_k=1$ and $g_S=1$, applying the residual product in
Equation~\ref{sup:expansion} to $\mathbf h_t$ gives the full field.
For this bound, apply the same fixed operators to the same input in both
fields. The additive field in Equation~\ref{eq:additive-controls} then
retains the identity and first-order terms. Write
$a_k=\|\mathbf T_k\|_2$ and $a_\Sigma=\sum_k a_k$. Then
\begin{equation}
\begin{aligned}
    \|\Phi_{\theta,t}(\mathbf{h}_t)
      -\Phi^{\mathrm{add}}_{\theta,t}(\mathbf{h}_t)\|_2
    &\leq\left[\prod_k(1+a_k)-1-\sum_k a_k\right]\|\mathbf{h}_t\|_2\\
    &\leq(e^{a_\Sigma}-1-a_\Sigma)\|\mathbf{h}_t\|_2.
\end{aligned}
\label{supp-eq:truncation-bound}
\end{equation}
To obtain the first inequality, expand the product, subtract its identity
and first-order terms, and bound each remaining ordered product by the
product of the individual norms. The second inequality follows from
$1+a_k\leq e^{a_k}$. The remainder is therefore $O(a_\Sigma^2)$ as
$a_\Sigma\to0$.

This is a pointwise statement for the ungated product with its generated
operators held fixed. It is not a global Lipschitz bound on the adaptive network,
a claim about every gated coefficient choice, or a prediction that the
removed terms must improve an assessment score. The matched gated control
in Appendix~\ref{app:retrained-architecture} uses the same first-order
parameterization as Full and omits the higher-order sum. The two models
learn their weights in separate training runs.

\printbibliography[title={References}]